\PassOptionsToPackage{round,authoryear}{natbib}
\documentclass[11pt, a4paper, logo, copyright]{googlecloud}

\ifdefined\pdfinfoomitdate\pdfinfoomitdate 1\fi
\ifdefined\pdftrailerid\pdftrailerid{redacted}\fi
\ifdefined\XeTeXversion\microtypesetup{tracking=false}\fi

\usepackage{natbib}
\usepackage{array,multirow}
\usepackage{flafter}
\usepackage{placeins}
\usepackage{xurl}
\hypersetup{pdftitle={What Do Additional Agents Buy? A Controlled Comparison of Single- \& Multi-Agent Systems},pdfauthor={Max Ruiz Luyten, Rahul Duggal, Tomas Pfister, Mihaela van der Schaar, Jinsung Yoon},pdfsubject={A controlled comparison of optimized single-agent and multi-agent systems}}

\newcolumntype{Y}{>{\raggedright\arraybackslash}X}
\definecolor{saswin}{HTML}{1B5E91}
\definecolor{maswin}{HTML}{B83A1B}
\definecolor{neutraldiff}{HTML}{595959}
\newcommand{\dsas}[1]{\textcolor{saswin}{#1}}
\newcommand{\dmas}[1]{\textcolor{maswin}{#1}}
\newcommand{\dneu}[1]{\textcolor{neutraldiff}{#1}}

\title{What Do Additional Agents Buy? A Controlled Comparison of Single- \& Multi-Agent Systems}
\author[1,2,$\dagger$]{Max Ruiz Luyten}
\author[2]{Rahul Duggal}
\author[2]{Tomas Pfister}
\author[1]{Mihaela van der Schaar}
\author[2]{Jinsung Yoon}
\affil[1]{University of Cambridge}
\affil[2]{Google Cloud AI Research}
\renewcommand{\copyrightext}{\footerfont $^{\dagger}$Work done during an internship at Google Cloud AI Research.}

\providecommand{\tightlist}{\setlength{\itemsep}{2pt}\setlength{\parskip}{0pt}}

\begin{document}
\raggedbottom
\begin{abstract}
Should developers optimize a single-agent system (SAS) or build a multi-agent system (MAS)? Intuition suggests that additional agents, through specialized workflows and separate context windows, should improve performance by scaling test-time compute, dividing subtasks, and avoiding context contamination; we ask whether an optimized SAS can match those gains on modern backbones. We compare optimized SAS and MAS across reasoning, business automation, document research, and software engineering tasks with Claude Sonnet~4.6 and~5, Gemini~3.8 Flash, and Qwen3-235B. With the newest models tested (Sonnet~5 and Gemini~3.8 Flash), SAS match or beat every MAS across our benchmarks, usually at lower cost (up to three times cheaper) and up to three times lower median latency. In fact, when an optimizer can build either, it explores both but usually returns a SAS, as SAS candidates score best. More generally, on these models, no MAS outperforms running the same workflow in one context, provided the SAS uses the same test-time compute. On SWE-bench Lite, WideSearch, ADRS, and SkyDiscover, our SAS also match or beat human-designed published MAS, including recent systems reporting state-of-the-art or expert-level results. Across all settings, a MAS outperforms the best SAS only on the older or weaker backbones, Sonnet~4.6 and Qwen3-235B, where fresh subagent contexts counteract early stopping or accuracy plateaus on long trajectories. These results support a practical default on modern backbones: optimize a SAS first, and add agents only when a controlled comparison shows that they help.
\end{abstract}
\maketitle

\section{Introduction}
\label{sec:intro}

Teams of LLM agents, often called multi-agent systems (MAS), are a common design for hard tasks \citep{zhang2024chainofagents, parmar2025plangen, chen2025tumix, scientistone2026}, so much so that several automated methods to optimize them have been proposed \citep{aflow_iclr2025, flowbank2026}. In such systems, agents take specialized roles, check one another's work, explore paths in parallel, and split larger tasks \citep{autogen2024, metagpt2024, du2024, anthropic2025multiagent}. But a single-agent system (SAS) can also plan, use tools, and revise its answer, and evidence suggests a model can play several roles within one context \citep{wang2024spp}; furthermore, optimizing a SAS can substantially improve its performance \citep{gepa_iclr2026, autosaddler2026}. Clearly, \textbf{an optimized MAS should beat a weak SAS, but can it also beat an optimized SAS?}

\begin{figure}[t]
\centering
\includegraphics[width=\linewidth]{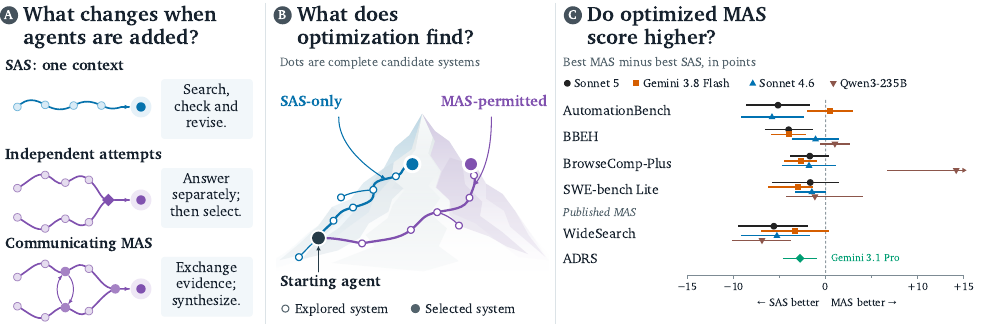}
\caption{\textbf{What additional agents buy, and how we test it.} \textbf{(a)} A SAS follows one persistent context, potentially through many turns, while a MAS produces an answer based on two or more separate contexts, whose outputs are aggregated or shared as messages before the answer. \textbf{(b)} Both sides are optimized from the same starting agent (e.g., SAS-only versus MAS-permitted search), selected, and evaluated on separate splits. \textbf{(c)} Best MAS minus best SAS at the base budget across our experiments, including automatically optimized, hand-designed, and single-context systems (Sections~\ref{sec:experiments}--\ref{sec:sx}).}
\label{fig:overview}
\end{figure}

More specifically, we ask what additional agents provide when both the MAS and SAS receive comparable optimization effort (Figure~\ref{fig:overview}). Prior work attributes MAS gains to a better workflow of specialized roles, in which agents check one another's work \citep{metagpt2024, du2024}; more compute \citep{anthropic2025multiagent}; independent attempts, whose answers are then aggregated \citep{wang2024moa, debatevote2025}; and a fresh context window for each part of a large task \citep{zhang2024chainofagents, anthropic2025multiagent}. None of these obviously requires separate agents, especially as SAS gain more elaborate tools and behaviors, and we should not assume that a model, like a person, necessarily struggles to switch roles or to temporarily set an earlier attempt aside. In principle, given the same budget, a SAS could play the MAS's roles in sequence, spend the budget of a second attempt investigating further, and compact earlier turns or keep retrievable notes when a task outgrows its context window.

In a controlled setting, we first compare published SAS and MAS optimizers on three benchmarks: BBEH \citep{bbeh_acl2025}, AutomationBench \citep{automationbench2026}, and BrowseComp-Plus \citep{browsecompplus_acl2026}. We also compare hand-designed systems on BrowseComp-Plus and SWE-bench Lite \citep{jimenez2024swebench, badertdinov2025swerebench}, spanning Claude Sonnet~4.6 and~5, Gemini~3.8 Flash, and Qwen3-235B. Finally, we turn to practical comparisons against human-designed published MAS on SWE-bench Lite \citep{phan2025hyperagent}, WideSearch \citep{widesearch2025}, and systems-research and algorithm-discovery problems from ADRS and SkyDiscover \citep{adrs2025, skydiscover2026}. Overall, we answer three questions.
\begin{itemize}
\tightlist
\item \textbf{Do optimized MAS beat optimized SAS?} \textit{Not with the newer models.} With Sonnet~5 and Gemini~3.8 Flash, automated MAS do not fare better than the best SAS, and when the same optimizer is allowed to build either, it usually returns a SAS. Similarly, on BrowseComp-Plus and SWE-bench Lite, hand-designed SAS match or outperform matched MAS, usually at lower cost and at lower median latency. Throughout our comparisons, a MAS significantly outperforms the best SAS only on the older Sonnet~4.6 and Qwen3-235B (Sections~\ref{sec:experiments}--\ref{sec:why_mas}).
\item \textbf{What can separate contexts do that one context cannot?} \textit{We do not find inherent accuracy gains from separate contexts on newer models.} Running each MAS workflow sequentially in one context matches or beats the MAS outside BrowseComp-Plus, and matching test-time compute closes the remaining BrowseComp-Plus gap on Sonnet~5 and Gemini~3.8 Flash. Separate contexts raise accuracy only on older or weaker backbones during open-ended document search, where fresh subagent contexts overcome early stopping in Sonnet~4.6 and single-context accuracy plateaus in Qwen3-235B (Section~\ref{sec:why_mas}).
\item \textbf{Do the findings extend to human-designed published MAS?} \textit{Yes.} On SWE-bench Lite, an optimized SAS outscores HyperAgent, an established human-designed coding MAS \citep{phan2025hyperagent}, at two-thirds of its cost. On WideSearch, a SAS with a notebook and compaction matches or outperforms A-MapReduce, a recent MAS that reports SOTA results \citep{amapreduce2026}, at about a third of its cost on frontier models. And on four ADRS and five SkyDiscover problems \citep{adrs2025, skydiscover2026}, a SAS also matches or outperforms ScientistOne's discovery system \citep{scientistone2026} (Section~\ref{sec:sx}).
\end{itemize}

Together, these results support a practical recommendation: \textit{optimize a SAS before exploring a MAS}. A SAS is simpler, usually cheaper and faster at the median, and on newer models, no MAS in our experiments significantly outperforms the best SAS. This is, however, not a broad case against MAS. Parallel subagents can cut tail latency on certain tasks (Section~\ref{sec:resources}), and we expect highly parallel MAS designs to result in significant latency improvements, even if at a comparable or lower performance per token. Heterogeneous designs are a separate question: our mixed-capability MAS, a frontier coordinator with cheaper subagents, traded substantial BrowseComp-Plus accuracy for its lower cost (Section~\ref{sec:resources}), but heterogeneous MAS or SAS with per-call model routing may still reach new points on the accuracy-vs.-cost Pareto frontier \citep{chen2023frugalgpt, ong2024routellm}.

\section{Setup and definitions}
\label{sec:setup}

\subsection{Single-agent systems, multi-agent systems, and optimization}
\label{sec:formalism}

We refer to \textbf{a context} as the sequence of messages, tool calls, and tool results that one model instance conditions on while working on a task. A \textbf{single-agent system (SAS)} produces its answer from one context, so every model call sees all earlier steps of that context, or a summary of them. It may make any number of model and tool calls, include instructions to play several roles \citep{wang2024spp}, revise its own answer \citep{madaan2023selfrefine}, and compact its context by replacing earlier turns with a summary. A \textbf{multi-agent system (MAS)} produces its answer from two or more contexts that are started separately, so each agent sees only its own context and what the others send it \citep{autogen2024, anthropic2025multiagent}. In a \textbf{communicating MAS}, agents exchange messages while they work, as in role-based MAS and debates \citep{metagpt2024, du2024}. An \textbf{independent-attempts} MAS runs agents separately and combines their answers through a selector or vote, as in self-consistency and repeated sampling \citep{wang2023selfconsistency, brown2024monkeys}.

We refer to \textbf{optimization} as proposing, evaluating, and selecting systems (either SAS or MAS) on development tasks. Published optimizers do this automatically by editing prompts and code, adding or removing subagents, or modifying MAS workflows \citep{gepa_iclr2026, autosaddler2026, aflow_iclr2025, flowbank2026}; \textbf{hand-designed} systems are instead refined iteratively without an optimizer, on the same development tasks and without viewing test tasks. In practice, an optimizer designed to build MAS \citep{aflow_iclr2025, flowbank2026} can yield a single-context system, so we classify each system by the contexts actually run rather than by whether its optimizer could explore MAS. To ensure a fair comparison, each experiment gives all optimizers the same development tasks and optimization budget (Appendices~\ref{app:development} and~\ref{app:budgets}).

\subsection{Benchmarks and test tasks}
\label{sec:fresh}

Our benchmark selection follows recent work on MAS and focuses on benchmarks where newer models still have room for improvement \citep{evomas2026} (Table~\ref{tab:benchmarks}). \textbf{BBEH} (BIG-Bench Extra Hard) tests reasoning without tools across 23 task families \citep{bbeh_acl2025}; EvoMAS, a recent MAS optimizer, also reports results on it \citep{evomas2026}. \textbf{AutomationBench} asks an agent to carry out business tasks across applications such as a CRM, email, and calendar through APIs, and scores the applications' final state \citep{automationbench2026}. It is recent and far from saturated, so we use it instead of WorkBench, the tool-use benchmark in EvoMAS and in a recent study of MAS scaling \citep{evomas2026, scaling2026}. \textbf{BrowseComp-Plus} requires an agent to find evidence in a fixed document corpus, with answers scored by a model judge \citep{browsecompplus_acl2026}. Document research is a typical setting for MAS \citep{anthropic2025multiagent, scaling2026}, and the same scaling study also uses this benchmark \citep{scaling2026}. \textbf{SWE-bench Lite} tests repository-level software engineering on all 300 of its test instances across 12 Python repositories \citep{jimenez2024swebench}. Because its official development split has only 23 instances, we draw additional development instances from SWE-rebench \citep{badertdinov2025swerebench} and evaluate only on SWE-bench Lite's 300 test instances.

\begin{table}[!ht]
\caption{\textbf{Benchmarks and experiments.} Entries give the section reporting each experiment; -- indicates combinations not run. Details are in Appendices~\ref{app:splits}--\ref{app:budgets}.}
\label{tab:benchmarks}
\centering\small
\setlength{\tabcolsep}{7pt}
\begin{tabular}{@{}lccccc@{}}
\toprule
Benchmark & \begin{tabular}[b]{@{}c@{}}Automated\\optimizers\end{tabular} & \begin{tabular}[b]{@{}c@{}}Hand-designed\\SAS vs.\ MAS\end{tabular} & \begin{tabular}[b]{@{}c@{}}Single-context\\versions\end{tabular} & \begin{tabular}[b]{@{}c@{}}Compute\\scaling\end{tabular} & \begin{tabular}[b]{@{}c@{}}Published\\MAS\end{tabular} \\
\midrule
BBEH & \S\ref{sec:opt_results} & -- & \S\ref{sec:mechanisms} & -- & -- \\
AutomationBench & \S\ref{sec:opt_results} & -- & \S\ref{sec:mechanisms} & -- & -- \\
BrowseComp-Plus & \S\ref{sec:opt_results} & \S\ref{sec:opt_results} & \S\ref{sec:mechanisms} & \S\ref{sec:resources} & -- \\
SWE-bench Lite & -- & \S\ref{sec:opt_results} & \S\ref{sec:mechanisms}, \S\ref{sec:sx} & \S\ref{sec:resources} & \S\ref{sec:sx} \\
WideSearch & -- & -- & \S\ref{sec:mechanisms}, \S\ref{sec:sx} & -- & \S\ref{sec:sx} \\
ADRS \& SkyDiscover & -- & -- & -- & -- & \S\ref{sec:sx} \\
\bottomrule
\end{tabular}
\end{table}

We also include two longer-horizon settings with recently published MAS. \textbf{WideSearch} evaluates tables built from many web facts \citep{widesearch2025}, while four systems-research problems (\textbf{ADRS}) plus five mathematical and signal-processing problems (\textbf{SkyDiscover}) test how well an agent improves a program against a fixed metric \citep{adrs2025, skydiscover2026}. These tasks are too long and costly for the iterative evaluations automated optimizers need. We therefore compare hand-built SAS against the published MAS built for them: A-MapReduce \citep{amapreduce2026} and ScientistOne's discovery system \citep{scientistone2026} (Section~\ref{sec:sx}). On SWE-bench Lite, we likewise compare our optimized SAS against HyperAgent, a human-designed four-role coding MAS \citep{phan2025hyperagent}.

On each benchmark, the \textbf{starting agent} $S_0$ is a SAS based on the benchmark's baseline and prompts, whose scores we report next to every optimized system (Appendix~\ref{app:system_definitions}).\footnote{Reporting $S_0$ alongside every optimized pair makes validation overfitting visible when a selected candidate trails $S_0$ on the broader test set.} Our experiments span Gemini~3.8 Flash and Claude Sonnet~5 alongside an older generation, Sonnet~4.6, and a weaker open-weight model, Qwen3-235B, to test how model capability shapes the comparison. The ScientistOne evaluation runs on its published backbone, Gemini~3.1 Pro, and a mixed-capability test in Section~\ref{sec:resources} pairs Sonnet~5 with Claude Haiku~4.5 (Appendix~\ref{app:budgets}). Before any optimization, we split each experiment's tasks into \textbf{training tasks}, on which optimizers revise candidate systems, \textbf{validation tasks}, which choose the system each method returns, and \textbf{test tasks} \citep{dwork2015holdout}. Splits are random but balanced across BBEH's task families and AutomationBench's domains (Appendix~\ref{app:splits}).

We compare two systems by their paired difference on the same test tasks: the MAS's score minus the SAS's, in percentage points (points), so positive values favor the MAS. Pairing cancels differences in task difficulty, so the difference interval is more precise than the intervals for the two scores. Bracketed ranges are 95\% confidence intervals. Result tables color MAS-minus-SAS differences that remain significant after Holm correction (Appendix~\ref{app:statistics}) when favoring the \dsas{SAS} or the \dmas{MAS}, and \dneu{gray} otherwise.

\section{Do optimized MAS beat optimized SAS?}
\label{sec:experiments}

\subsection{Optimizers and selection}

We test automated optimization in three steps that progressively isolate the effect of adding agents from differences between optimizers (Appendix~\ref{app:development}). \textbf{First}, our \textit{optimizer survey} compares published SAS and MAS optimizers under shared optimization budgets. Two optimize SAS from $S_0$: GEPA \citep{gepa_iclr2026} revises instructions, and AutoSaddler \citep{autosaddler2026} revises both code and prompts; AFlow \citep{aflow_iclr2025} and FlowBank \citep{flowbank2026} search over MAS workflows from their own templates. We also include a code-editing GEPA variant that edits both code and prompts, either with permission to build MAS (\textit{MAS-permitted}) or without it (\textit{SAS-only}). From the returned systems (including $S_0$ in the SAS pool), we compare the validation winners: the \textit{selected SAS} and the \textit{selected MAS}.

Because optimizers differ in their templates and search operators, two further designs hold the optimizer and its starting point fixed, varying only what search may build. \textbf{Second}, starting from our strongest SAS on each benchmark (the \textit{seed agent}), we run code-editing GEPA repeatedly under the \textit{MAS-permitted} and \textit{SAS-only} policies to test whether allowing additional agents on top of an optimized SAS helps. \textbf{Third}, starting from $S_0$, we run AutoSaddler three times under \textit{MAS-required} (keeping only MAS candidates) versus \textit{SAS-only} to test how the two kinds of search compare under the same optimizer. Sonnet~5 proposes candidate edits for both SAS and MAS searches, holding proposal quality fixed across sides (replicated with Sonnet~4.6 proposing in Appendix~\ref{app:policy}).

\subsection{Results}
\label{sec:opt_results}

\paragraph{Optimizer survey.} With Sonnet~5 and Gemini~3.8 Flash, the selected MAS significantly outperforms the selected SAS only on AutomationBench with Gemini~3.8 Flash (Table~\ref{tab:summary}, top), where that SAS overfit validation and trails even $S_0$, and FlowBank's own workflow run in one context, itself a SAS, matches the MAS ($55.5\%$ versus $56.0\%$; Appendix~\ref{app:all_candidates}). The two tie within noise on AutomationBench with Sonnet~5 and on BrowseComp-Plus with Sonnet~5, whereas on BBEH the SAS scores significantly higher on both models (Appendix~\ref{app:all_candidates}). Upon inspection, we trace this BBEH SAS lead to a prompt instruction discovered by AutoSaddler that boosts one task family, rather than to single-context superiority itself (Appendix~\ref{app:bbeh_ingredients}). Sequential subagent handoffs also make the selected MAS 1.2 to 2.7 times slower at the median and up to 2.5 times as costly, so penalizing cost or latency still favors the SAS (Appendix~\ref{app:cost}).

\begin{table}[t]
\caption{\textbf{Optimized SAS and MAS.} Test score (\%) of $S_0$, the optimized SAS, and the optimized MAS (best in bold, second-best underlined), and MAS minus SAS in points (Appendix~\ref{app:splits}). Top: automated optimizer survey; bottom: hand-designed systems under matched optimization budgets.}
\label{tab:summary}
\centering\small
\setlength{\tabcolsep}{4pt}
\begin{tabular}{@{}llrrrl@{}}
\toprule
Benchmark & Model & $S_0$ & SAS & MAS & MAS $-$ SAS (points) \\
\midrule
\multicolumn{6}{@{}l}{\textit{Automated optimizer survey}} \\
AutomationBench & Claude Sonnet 5 & 26.8 & \textbf{37.5} & \underline{33.2} & \dneu{$-4.3$ $[-8.0, -0.7]$} \\
 & Gemini 3.8 Flash & \underline{48.5} & 47.2 & \textbf{56.0} & \dmas{$+8.8$ $[+5.2, +12.5]$} \\
 & Claude Sonnet 4.6 & 23.8 & \textbf{31.8} & \underline{26.0} & \dsas{$-5.8$ $[-9.2, -2.3]$} \\
\addlinespace
BBEH & Claude Sonnet 5 & \underline{74.3} & \textbf{77.7} & 73.6 & \dsas{$-4.0$ $[-6.6, -1.4]$} \\
 & Gemini 3.8 Flash & 76.5 & \textbf{82.0} & \underline{78.0} & \dsas{$-4.0$ $[-5.9, -2.1]$} \\
 & Claude Sonnet 4.6 & 69.4 & \textbf{76.0} & \underline{74.9} & \dneu{$-1.1$ $[-3.7, +1.5]$} \\
\addlinespace
BrowseComp-Plus & Claude Sonnet 5 & \textbf{69.3} & 67.1 & \underline{68.4} & \dneu{$+1.3$ $[-1.0, +3.6]$} \\
 & Gemini 3.8 Flash & \textbf{80.1} & \textbf{80.1} & -- & -- \\
 & Claude Sonnet 4.6 & \underline{66.1} & \underline{66.1} & \textbf{70.2} & \dmas{$+4.1$ $[+2.1, +6.2]$} \\
\midrule
\multicolumn{6}{@{}l}{\textit{Hand-designed systems}} \\
BrowseComp-Plus & Claude Sonnet 5 & 69.3 & \textbf{79.0} & \underline{77.3} & \dneu{$-1.7$ $[-3.9, +0.4]$} \\
 & Gemini 3.8 Flash & 80.1 & \textbf{86.1} & \underline{83.4} & \dsas{$-2.7$ $[-4.5, -0.9]$} \\
 & Claude Sonnet 4.6 & 66.1 & \textbf{75.0} & \underline{73.2} & \dneu{$-1.8$ $[-4.8, +1.1]$} \\
\addlinespace
SWE-bench Lite & Claude Sonnet 5 & \underline{73.5} & \textbf{74.3} & 72.7 & \dneu{$-1.7$ $[-5.8, +1.4]$} \\
 & Gemini 3.8 Flash & 61.0 & \textbf{69.8} & \underline{66.8} & \dneu{$-3.0$ $[-6.3, -1.3]$} \\
 & Claude Sonnet 4.6 & \textbf{67.0} & \underline{66.8} & 65.3 & \dneu{$-1.5$ $[-3.3, 0.0]$} \\
 & Qwen3-235B & \textbf{29.8} & \textbf{29.8} & \underline{28.7} & \dneu{$-1.2$ $[-4.3, +4.0]$} \\
\bottomrule
\end{tabular}
\par\smallskip\footnotesize $S_0$ won SAS validation ($\text{SAS} = S_0$) in the BrowseComp-Plus survey (Gemini~3.8 Flash, Sonnet~4.6) and on SWE-bench Lite (Qwen3-235B); -- indicates all optimizers returned a SAS.
\end{table}

\paragraph{Controlled searches.} When allowed to build MAS, the MAS-permitted GEPA optimizer explores them, but a MAS rarely wins on validation. On BBEH, 35.0\% of its candidates are MAS, yet only 1 of 24 searches returned one; similarly, only 1 of 28 searches returned a MAS on BrowseComp-Plus. Consequently, averaged across Sonnet~5 and Gemini~3.8 Flash, permitting MAS leaves the expected test score of a returned system unchanged ($-0.1$ points on BBEH and $+0.3$ points on BrowseComp-Plus; Table~\ref{tab:app_search} in Appendix~\ref{sec:repaired}).

\paragraph{Exceptions with Sonnet~4.6.} Apart from AutomationBench with Gemini~3.8 Flash, across our comparisons of automatically optimized systems, a MAS significantly outperforms its SAS counterpart only on the older Sonnet~4.6. In the BrowseComp-Plus survey, the selected MAS leads by 4.1 points because SAS optimizers returned $S_0$ unchanged while separate subagent contexts use more search budget by design (Table~\ref{tab:summary}; Section~\ref{sec:why_mas}). Similarly, when AutoSaddler is forced to build a MAS on BBEH, it beats its SAS-only variant on Sonnet~4.6 alone ($+4.5$ to $+7.3$ points; Table~\ref{tab:app_policy}). In the winning MAS, the gain comes from a reviewer agent that simply repairs malformed final answers. Running that same workflow in one context matches or beats the MAS (Appendix~\ref{app:policy}), showing that separate contexts are not causing the gain.

\paragraph{Hand-designed systems.} Selecting among many candidates on about 100 validation tasks can overfit, as on AutomationBench with Gemini~3.8 Flash and BrowseComp-Plus with Sonnet~5. To test whether automated search misses stronger multi-agent designs, we hand-design a SAS and a MAS under comparable budgets on BrowseComp-Plus and SWE-bench Lite (Table~\ref{tab:summary}, bottom). On BrowseComp-Plus, a \textit{parallel-research MAS} that dispatches concurrent subagents beats the unoptimized $S_0$ with Sonnet~5 (Appendix~\ref{app:research_development}), showing how comparing an engineered MAS against a plain $S_0$ can overstate the inherent benefit of multiple agents. Once it undergoes optimization, the SAS matches the MAS on Claude Sonnet~4.6 and~5, and significantly beats it on Gemini~3.8 Flash (Appendix~\ref{app:research_development}).

The same pattern holds on SWE-bench Lite, where our MAS separates repository localization and fault specification from patch editing (Appendix~\ref{app:research_development}). On Gemini~3.8 Flash, the MAS beats $S_0$ by 5.8 points before SAS optimization. Matched SAS optimization, however, raises accuracy by 8.8 points, leaving the SAS ahead of the MAS (Table~\ref{tab:summary}, bottom). Optimization on both sides changes scores far less on Claude Sonnet~4.6 and~5 and Qwen3-235B. Even so, the SAS matches or leads the MAS across all four models at equal or lower cost and lower latency (Appendix~\ref{app:cost}). We also test \textbf{Claude Code} with subagents enabled, which also fails to outperform our SAS, incurring a higher cost (Appendix~\ref{app:research_development}).

\begin{table}[t]
\caption{\textbf{MAS vs.\ their single-context versions.} MAS minus its single-context version (points) across our benchmarks (Appendices~\ref{app:conversion} and~\ref{app:sx_results}).}
\label{tab:conversion}
\centering\footnotesize
\setlength{\tabcolsep}{2.4pt}
\begin{tabular}{@{}llllll@{}}
\toprule
Benchmark & MAS & Sonnet 5 & Gemini 3.8 Flash & Sonnet 4.6 & Qwen3-235B \\
\midrule
AutomationBench & Selected & \dsas{$-5.2$ $[-8.7, -1.7]$} & \dneu{$+0.5$ $[-2.0, +3.0]$} & \dsas{$-5.2$ $[-8.7, -1.8]$} & -- \\
 & MAS-required & \dneu{$+4.3$ $[-5.5, +14.3]$} & \dneu{$+0.8$ $[-1.1, +2.7]$} & \dneu{$+0.8$ $[-1.3, +2.9]$} & -- \\
BBEH & Selected & \dneu{$-0.1$ $[-0.9, +0.8]$} & \dsas{$-1.4$ $[-2.1, -0.7]$} & \dneu{$+0.5$ $[-0.4, +1.3]$} & \dneu{$+2.2$ $[-1.6, +6.1]$} \\
 & MAS-required & \dneu{$+0.4$ $[-0.7, +1.5]$} & \dneu{$+0.5$ $[-0.4, +1.5]$} & \dsas{$-1.8$ $[-3.0, -0.5]$} & \dneu{$+1.0$ $[-0.6, +2.6]$} \\
BrowseComp-Plus & Selected & \dmas{$+2.9$ $[+0.5, +5.3]$} & -- & \dmas{$+3.6$ $[+1.5, +5.8]$} & -- \\
 & Parallel-research & \dmas{$+7.0$ $[+5.0, +9.1]$} & \dneu{$-0.5$ $[-2.1, +1.2]$} & \dmas{$+4.5$ $[+1.9, +7.1]$} & -- \\
SWE-bench Lite & Hand-designed & \dneu{$-0.5$ $[-1.8, +2.1]$} & \dneu{$-3.0$ $[-6.5, -0.2]$} & \dneu{$-1.0$ $[-3.3, +1.1]$} & \dneu{$+2.5$ $[-2.1, +9.4]$} \\
 & HyperAgent & -- & -- & \dneu{$-1.7$ $[-4.8, +1.6]$} & -- \\
WideSearch & Ported A-MapReduce & \dneu{$+1.8$ $[-2.2, +5.9]$} & \dsas{$-10.8$ $[-16.2, -5.5]$} & \dsas{$-11.2$ $[-17.2, -5.3]$} & \dneu{$+0.9$ $[-2.0, +3.8]$} \\
\bottomrule
\end{tabular}
\par\smallskip\footnotesize -- indicates all optimizers returned a SAS or the model was not run.
\end{table}

\section{What can separate contexts do that one context cannot?}
\label{sec:why_mas}

\subsection{Running MAS workflows in one context}
\label{sec:mechanisms}

Section~\ref{sec:experiments} compares separately optimized systems, which still differ in their prompts and workflows. To test directly whether any helpful MAS behavior requires separate contexts, we hold the workflow, prompts, tools, and budget fixed and vary only whether agents run in isolated contexts. Following OneFlow \citep{oneflow2026}, we run each MAS's exact program as sequential turns of one continuing context (its \textit{single-context version}) across Section~\ref{sec:experiments}'s systems and two published MAS from Section~\ref{sec:sx}. On WideSearch, the single-context version also reads web pages differently (Appendix~\ref{app:widesearch}). If role specialization, self-critique, or staged verification works inherently better on isolated contexts, the MAS should beat its single-context version.

Outside BrowseComp-Plus, no MAS significantly outperforms its single-context version on any model, and several score significantly worse (Table~\ref{tab:conversion}). Across reasoning, business automation, software engineering, and table construction, one continuing context is sufficient to execute multi-role workflows, review steps, and staged plans at least as accurately as separate agents, while avoiding handoff loss when subagents drop needed context.

BrowseComp-Plus on Claude Sonnet~4.6 and~5 is the only exception: both the selected MAS and the parallel-research MAS significantly beat their single-context versions ($+2.9$ to $+7.0$ points; Table~\ref{tab:conversion}). When three research phases share one growing context, Sonnet~5 curtails later phases early, averaging roughly 10, 4, and 3 model calls across the three phases versus 12 to 13 per subagent in separate contexts (Appendix~\ref{app:conversion}). Separate contexts on BrowseComp-Plus therefore act as an implicit mechanism to spend more test-time compute, motivating a direct test of whether one context matches a MAS once both spend the same compute budget.

\begin{table}[t]
\caption{\textbf{Scaling with budget on BrowseComp-Plus.} Accuracy (\%) on 368 test queries (120 for Qwen3-235B), mean cost per query (US\$) in parentheses, and difference from the base or continuation agent in points (model calls and latencies in Appendix~\ref{app:research_fresh}).}
\label{tab:research_summary}
\centering\scriptsize
\setlength{\tabcolsep}{1.5pt}
\resizebox{\linewidth}{!}{%
\begin{tabular}{@{}lrlrlrlrl@{}}
\toprule
 & \multicolumn{2}{c}{Sonnet 5} & \multicolumn{2}{c}{Gemini 3.8 Flash} & \multicolumn{2}{c}{Sonnet 4.6} & \multicolumn{2}{c}{Qwen3-235B} \\
\cmidrule(lr){2-3}\cmidrule(lr){4-5}\cmidrule(lr){6-7}\cmidrule(l){8-9}
System & Acc.\ (\$) & Diff. & Acc.\ (\$) & Diff. & Acc.\ (\$) & Diff. & Acc.\ (\$) & Diff. \\
\midrule
\multicolumn{9}{@{}l}{\textit{1$\times$ budget}} \\
Base & 78.0 (1.24) & -- & 87.5 (0.45) & -- & 76.4 (3.08) & -- & 17.5 (0.52) & -- \\
MAS & 66.8 (0.90) & \dsas{$-11.1$ $[-15.5, -6.8]$} & 86.1 (0.47) & \dneu{$-1.4$ $[-3.8, +1.1]$} & 66.3 (2.84) & \dsas{$-10.1$ $[-14.1, -6.3]$} & 31.7 (0.37) & \dmas{$+14.2$ $[+6.7, +21.7]$} \\
\addlinespace
\multicolumn{9}{@{}l}{\textit{2$\times$ budget}} \\
Cont. & 82.6 (2.60) & -- & 90.2 (0.65) & -- & 77.2 (4.51) & -- & 21.7 (1.11) & -- \\
2 att. & 84.2 (2.62) & \dneu{$+1.6$ $[-1.6, +4.6]$} & 87.2 (0.95) & \dneu{$-3.0$ $[-5.4, -0.5]$} & 81.3 (6.09) & \dneu{$+4.1$ $[+0.8, +7.3]$} & 21.7 (1.10) & \dneu{$0.0$ $[-6.7, +7.5]$} \\
MAS & 83.7 (3.03) & \dneu{$+1.1$ $[-1.9, +4.4]$} & 89.1 (0.80) & \dneu{$-1.1$ $[-3.3, +1.1]$} & 80.4 (6.87) & \dneu{$+3.3$ $[-0.3, +6.8]$} & 34.2 (0.99) & \dmas{$+12.5$ $[+5.0, +20.0]$} \\
\addlinespace
\multicolumn{9}{@{}l}{\textit{4$\times$ budget}} \\
Cont. & 85.3 (3.10) & -- & 90.5 (0.76) & -- & 77.2 (6.14) & -- & 21.7 (1.65) & -- \\
4 att. & 87.0 (5.32) & \dneu{$+1.6$ $[-1.4, +4.6]$} & 89.4 (1.93) & \dneu{$-1.1$ $[-3.3, +1.1]$} & 84.0 (12.17) & \dmas{$+6.8$ $[+3.3, +10.3]$} & 26.7 (2.21) & \dneu{$+5.0$ $[-2.5, +12.5]$} \\
MAS & 87.0 (4.14) & \dneu{$+1.6$ $[-1.6, +4.9]$} & 90.2 (1.25) & \dneu{$-0.3$ $[-2.2, +1.6]$} & 82.6 (9.91) & \dmas{$+5.4$ $[+1.9, +9.0]$} & 37.5 (2.02) & \dmas{$+15.8$ $[+7.5, +24.2]$} \\
\bottomrule
\end{tabular}%
}
\end{table}

\subsection{How should extra compute be spent?}
\label{sec:resources}

To separate fresh contexts from test-time compute \citep{liu2026bats, li2026generalagenttts}, we compare four designs on BrowseComp-Plus at 1$\times$, 2$\times$, and 4$\times$ budgets (Appendix~\ref{app:research_fresh}):
\begin{itemize}
\tightlist
\item \textbf{Base agent} (1$\times$, SAS): Section~\ref{sec:experiments}'s hand-designed SAS. In one context, it searches and reads documents, checks every constraint of the query against opened passages, and resumes search before answering if any constraint remains unverified (Appendix~\ref{app:research_development}).
\item \textbf{Continuation agent} (2$\times$ and 4$\times$, SAS): extends the base agent with an iterative check-and-search loop in one compacting context. After drafting an initial answer, it audits that answer for unverified constraints or open alternatives and runs follow-up search rounds until confident or out of budget.
\item \textbf{Attempts with selection} (2$\times$ and 4$\times$, MAS): runs two or four independent copies of the 1$\times$ base agent in separate contexts, then passes their answers, reports, and retrieved passages to a selector agent.
\item \textbf{Communicating MAS} (1$\times$, 2$\times$, and 4$\times$, MAS): follows the same multi-round audit-and-search loop as the continuation agent, but a coordinator dispatches three parallel researcher subagents in separate contexts and synthesizes their findings.
\end{itemize}

\paragraph{Newer models scale well in one context.} On Gemini~3.8 Flash and Sonnet~5, explicit continuation in one compacting context matches both the communicating MAS and independent attempts at 2$\times$ and 4$\times$ (Table~\ref{tab:research_summary}). Conversely, running that multi-round MAS at the 1$\times$ budget splits 60 model calls across rounds and researchers, starving each context of verification turns and hurting accuracy on Sonnet~4.6, Sonnet~5, and Gemini~3.8 Flash (significantly so on Claude Sonnet~4.6 and~5).

\paragraph{Cost and tail latency.} On Sonnet~5 and Gemini~3.8 Flash, under shared model-call limits, the MAS costs 1.2 to 1.6 times as much as the continuation agent. A SAS reuses most of its prefix from the cache at reduced rates, whereas a MAS writes each subagent context fresh and generates 1.7 times as many output tokens in handoff reports (Appendix~\ref{app:cost}). Because its researchers query documents concurrently, however, the MAS's 90th-percentile latency is 0.68 to 0.88 times that of the SAS.

\paragraph{Older or weaker backbones benefit from fresh contexts in open-ended search.} Whether a SAS converts a larger budget into higher accuracy depends on its ability to sustain a long single-context investigation. Running these frontier-tuned systems on Sonnet~4.6, the continuation agent stops early and its accuracy stays flat across budgets, so independent attempts and subagents both raise accuracy by spending the unused budget. On Qwen3-235B, the continuation agent uses the increased budget but plateaus in accuracy, whereas dividing the search into narrower subagent subtasks significantly raises accuracy as budget increases (Table~\ref{tab:research_summary}; Appendix~\ref{app:research_fresh}). Across our four models, the 4$\times$ MAS gain over continuation shrinks monotonically with model capability: $+15.8$ points on Qwen3-235B, $+5.4$ on Sonnet~4.6, $+1.6$ on Sonnet~5, and $-0.3$ on Gemini~3.8 Flash. This behavior contrasts with settings where there is external feedback indicating whether further effort is needed, such as in SWE-bench Lite: guided by failing tests, Sonnet~4.6 sustains effort and matches the MAS (Appendix~\ref{app:swe_compute}).

\paragraph{Mixed-capability MAS.} A natural reason to use a MAS is to pair a frontier coordinator with cheaper worker subagents. As a small check on one such setting, we combine a Sonnet~5 coordinator with parallel Haiku~4.5 researchers at 1$\times$ and 2$\times$ budgets on BrowseComp-Plus (Appendix~\ref{app:bcp_het}). Relative to just 2$\times$ Haiku~4.5 continuation, the Sonnet~5 coordinator raises accuracy by $+20.4$ points, and compared with the Sonnet~5 SAS, this MAS cuts cost to 0.39$\times$ and 0.56$\times$ but scores much lower. In fact, the Sonnet~5 base agent beats the 2$\times$ mixed MAS on both accuracy and cost. Of course, this is a small test in one setting, so we make no general claim about heterogeneous MAS; comparing broader mixed-model MAS designs against mixed-model optimized SAS is an open direction for future work.

\section{Can SAS match the performance of published MAS?}
\label{sec:sx}

Beyond our own hand-designed systems, we test whether SAS also match human-designed published MAS, including a more established SWE-bench MAS and two more recent systems reporting state-of-the-art results on long-horizon tasks.

\subsection{HyperAgent on SWE-bench Lite}
\label{sec:hyperagent}

HyperAgent is a published human-designed MAS that orchestrates Planner, Navigator, Editor, and Executor subagents in separate contexts \citep{phan2025hyperagent}. We test our optimized SAS from Section~\ref{sec:experiments} against HyperAgent on Sonnet~4.6 on SWE-bench Lite (Appendix~\ref{app:hyperagent}). Our SAS achieves $66.2\%$ at US\$0.87 per instance versus $60.0\%$ at US\$1.29 for HyperAgent, a MAS-minus-SAS difference of $-6.2$ points $[-8.1, -1.6]$. HyperAgent also scores $-1.7$ points $[-4.8, +1.6]$ relative to its own single-context version, so isolating its four roles across subagents raises cost without improving accuracy.

\subsection{WideSearch}
\label{sec:widesearch}

\textbf{Task and published MAS.} WideSearch asks an agent to assemble a table of up to 1,458 rows from many separately found facts \citep{widesearch2025}, a long-horizon task where fresh context windows should help. A-MapReduce, a MAS built for this benchmark, splits the table into batches for parallel map agents that read model-summarized web pages and merges their rows \citep{amapreduce2026}.

\textbf{Notebook SAS and matched optimization.} We built a SAS for this benchmark, the \textit{notebook agent}: it records rows and sources in a host-rendered notebook, recalls read passages on demand, and compacts its context near 90,000 estimated tokens. For fairness, we optimized the notebook agent across five iterations on 32 development tasks with Sonnet~5, and likewise optimized A-MapReduce across five iterations with adaptations for each model (Appendix~\ref{app:widesearch}). Alongside both optimized systems, we evaluate A-MapReduce as published (\textit{ported A-MapReduce}) and its single-context version, the \textit{procedure in one context}, with compaction.

\begin{table}[t]
\caption{\textbf{WideSearch.} Row F1 and item F1 (\%, best in bold), mean cost per task (US\$), and Row F1 differences (points) across four models (Appendix~\ref{app:sx_results}).}
\label{tab:widesearch}
\centering\footnotesize
\setlength{\tabcolsep}{4pt}
\begin{tabularx}{\textwidth}{@{}Yrrrr@{}}
\toprule
System / comparison & Sonnet 5 & \begin{tabular}[b]{@{}r@{}}Gemini\\3.8 Flash\end{tabular} & Sonnet 4.6 & Qwen3-235B \\
\midrule
\multicolumn{5}{@{}l}{\textit{Row F1 / item F1 (\%) and mean cost per task (US\$)}} \\
Notebook agent (SAS) & \textbf{49.5 / 73.8} (\$3.14) & \textbf{52.3 / 75.9} (\$2.64) & \textbf{48.4 / 73.8} (\$6.64) & \textbf{19.9 / 45.1} (\$1.07) \\
Optimized A-MapReduce & 43.9 / 66.0 (\$8.94) & 49.0 / 72.2 (\$8.53) & 43.1 / 64.0 (\$21.48) & 13.0 / 37.0 (\$0.71) \\
Ported A-MapReduce & 43.7 / 64.5 (\$13.76) & 31.3 / 45.4 (\$7.67) & 30.0 / 42.0 (\$16.61) & 12.8 / 37.5 (\$0.31) \\
Procedure in one context & 41.8 / 66.5 (\$2.69) & 42.0 / 64.0 (\$1.64) & 37.8 / 54.6 (\$6.45) & 11.9 / 33.6 (\$0.33) \\
\midrule
\multicolumn{5}{@{}l}{\textit{Row F1 differences}} \\
Optimized A-MapReduce $-$ SAS & \dsas{$-5.6$ $[-9.5, -1.9]$} & \dneu{$-3.3$ $[-7.0, +0.4]$} & \dsas{$-5.3$ $[-9.2, -1.7]$} & \dsas{$-6.9$ $[-10.2, -3.8]$} \\
A-MapReduce $-$ SAS & \dsas{$-5.9$ $[-10.2, -1.9]$} & \dsas{$-21.0$ $[-26.8, -15.5]$} & \dsas{$-18.4$ $[-24.0, -13.1]$} & \dsas{$-7.1$ $[-10.8, -3.6]$} \\
Optimized $-$ A-MapReduce & $+0.3$ $[-2.7, +3.6]$ & $+17.7$ $[+12.5, +23.1]$ & $+13.1$ $[+8.3, +18.2]$ & $+0.2$ $[-2.9, +3.2]$ \\
A-MapReduce $-$ one context & \dneu{$+1.8$ $[-2.2, +5.9]$} & \dsas{$-10.8$ $[-16.2, -5.5]$} & \dsas{$-11.2$ $[-17.2, -5.3]$} & \dneu{$+0.9$ $[-2.0, +3.8]$} \\
Optimized A-MapReduce $-$ ported one context & \dneu{$+2.1$ $[-1.2, +5.4]$} & \dmas{$+7.0$ $[+3.0, +11.0]$} & \dneu{$-1.4$ $[-6.2, +3.6]$} & \dneu{$+1.1$ $[-2.0, +4.2]$} \\
\bottomrule
\end{tabularx}
\end{table}

\begin{table}[t]
\caption{\textbf{ScientistOne's discovery system and our SAS with Gemini~3.1 Pro.} Raw metrics and mean improvement over the initial program (points, five runs per problem; bold marks the better evaluated system) on four ADRS problems and five SkyDiscover problems (Appendix~\ref{app:sx_scientistone}).}
\label{tab:scientistone}
\centering\footnotesize
\setlength{\tabcolsep}{4.5pt}
\begin{tabular}{@{}lrrrrrrrr@{}}
\toprule
 & & & \multicolumn{3}{c}{ScientistOne discovery (MAS)} & \multicolumn{3}{c}{SAS} \\
\cmidrule(lr){4-6}\cmidrule(l){7-9}
Problem & Initial & Published & Mean & Best & Impr. & Mean & Best & Impr. \\
\midrule
Cloudcast ($\downarrow$) & 1035.14 & 618.08 & 620.68 & \textbf{618.07} & 40.0 & \textbf{618.07} & \textbf{618.07} & \textbf{40.3} \\
EPLB ($\uparrow$) & 0.1264 & 0.1459 & 0.1381 & 0.1451 & 9.2 & \textbf{0.1451} & \textbf{0.1452} & \textbf{14.8} \\
LLM-SQL ($\uparrow$) & 0.6756 & 0.7222 & 0.7171 & 0.7265 & 6.2 & \textbf{0.7277} & \textbf{0.7314} & \textbf{7.7} \\
Transaction scheduling ($\uparrow$) & 2702 & 3906 & 3671 & 3999 & 35.9 & \textbf{3772} & \textbf{4119} & \textbf{39.6} \\
\midrule
SkyDiscover (5 problems) & -- & -- & -- & -- & 60.8 & -- & -- & \textbf{74.6} \\
\bottomrule
\end{tabular}
\end{table}

\textbf{Higher accuracy at one-third the cost and lower median latency.} Across all four models, our SAS notebook agent matches or outperforms both the original and optimized A-MapReduce (Table~\ref{tab:widesearch}), at roughly a third of the cost on the frontier models. Although A-MapReduce runs map workers in parallel, its median time is 1.2 to 2.9 times slower on the frontier models: manager decomposition, page summarization, and row merging multiply total work to roughly five times as many model calls. A-MapReduce also trails its own procedure in one context on Gemini~3.8 Flash and Sonnet~4.6. \textbf{Compaction avoids large context windows.} The notebook agent does not rely on an uncompacted long context window: it compacts in 79 to 93\% of runs, keeping median peak prompts at 132,000 to 160,000 tokens (Appendix~\ref{app:budgets}).

\subsection{ScientistOne's discovery system on ADRS and SkyDiscover}
\label{sec:scientistone}

\textbf{Systems and benchmarks.} ScientistOne is a four-stage research pipeline whose core program-evolution engine is its Stage~2 parallel multi-agent discovery system, which explores five branches across five iterations using ideator, solver, auditor, and checkpointer roles \citep{scientistone2026}. To isolate this discovery system, our SAS runs ScientistOne's solver with its coding tools and context compaction as one continuing context, guided by a plan, hypothesis table, and evidence log. Both systems run on Gemini~3.1 Pro with the same task specification and evaluation budget. We evaluate five runs per system on the four ADRS systems problems \citep{adrs2025} that ScientistOne was developed on. We also compare an independent SAS we built separately, and test ScientistOne's discovery system against our SAS on five SkyDiscover problems \citep{skydiscover2026} (Appendix~\ref{app:sx_scientistone}).

\textbf{Higher program improvements, even at equal spend.} On all four ADRS problems, our single-context adaptation matches or beats ScientistOne's discovery system, and the independent SAS leads on average, trailing within noise only on LLM-SQL (Tables~\ref{tab:scientistone} and~\ref{tab:app_scientistone}). Because longer prompts push 17.5\% of SAS model calls into Gemini~3.1 Pro's long-context rate, we also cap SAS runs at ScientistOne's per-problem dollar spend, which still leaves the SAS ahead on every ADRS problem and on SkyDiscover (Table~\ref{tab:app_scientistone}). At cost parity, our SAS leads on all five SkyDiscover problems, and its best programs also match or surpass the human SOTA reference scores in \citet{skydiscover2026} on all four mathematical problems (Appendix~\ref{app:sx_scientistone}).

\section{Related work}
\label{sec:related}

\textbf{Test-time compute.} Repeated sampling, voting, and search improve accuracy as inference compute grows \citep{wang2023selfconsistency, brown2024monkeys, snell2025testtime}, but extra compute does not help automatically \citep{chen2024morecalls}: agents need an explicit procedure to spend a larger budget well \citep{zhu2025agenttts, liu2026bats, li2026generalagenttts}. Here we test whether spending that budget effectively requires multiple agents or whether one continuing context suffices.

\textbf{MAS and their automatic design.} Recent optimizers search automatically over multi-agent prompts, graphs, code, and workflows \citep{gptswarm2024, adas_iclr2025, aflow_iclr2025, maas2025, mass_iclr2026, flowbank2026}, while parallel work optimizes SAS prompts and controller code \citep{gepa_iclr2026, autosaddler2026}. Our survey evaluates representative methods from both lines under shared task-evaluation budgets.

\textbf{Do MAS help?} Failure analyses trace multi-agent breakdowns to design, coordination, and verification errors \citep{mast_neurips2025}, and prior work suggests that majority voting alone accounts for most gains attributed to multi-agent debate \citep{debatevote2025, jwalapuram2026illusion}. More broadly, recent studies find that MAS gains depend strongly on the task and interaction structure \citep{scaling2026, drmamr2026, yoon2026arcticswarm}. Closest to ours, OneFlow runs MAS workflows in one context \citep{oneflow2026}, and recent studies compare SAS and MAS at equal token or inference cost \citep{tran2026, dylan2026equalcost}. We add matched optimization of both sides with published SAS and MAS optimizers, so that gains from optimization are not credited to additional agents, a comparison across model generations that shows where MAS still help, and head-to-head tests against human-designed published MAS, including state-of-the-art systems.

\section{Conclusion}
\label{sec:limitations}

What, then, do additional agents buy? Most gains credited to MAS come from stronger workflows and fuller use of test-time compute rather than from separate contexts themselves. Designing a MAS often makes structured steps such as planning, verification, and format repair explicit, yet running that same workflow in one continuing context matches or beats the MAS while avoiding handoff loss and prompt-cache misses. Fresh subagent contexts do raise accuracy in open-ended search when a model struggles to sustain a long investigation, overcoming early stopping on Sonnet~4.6 and accuracy plateaus on Qwen3-235B. Yet on Sonnet~5 and Gemini~3.8 Flash, explicit continuation and context compaction scale compute just as well in one context. On these models, parallel subagents mainly buy lower tail latency when subtasks run concurrently, at the price of higher cost.

Because modern frontier models can already switch roles, verify their own drafts, and compact long contexts effectively, adding agents rarely buys higher accuracy. Across Sonnet~5 and Gemini~3.8 Flash, no optimized MAS significantly outperforms the best SAS, and our SAS match or beat human-designed published MAS (including recent state-of-the-art systems) at up to three times lower cost. Separate contexts remain useful where one context is inherently limited, most clearly concurrency: a MAS may not buy more accuracy per token or dollar, but it can buy performance per unit of time. Routing subtasks across models of different cost and capability also remains promising \citep{chen2023frugalgpt, ong2024routellm}; our mixed-capability check covers only one coordinator--worker pairing.

For general agent design on modern frontier models, however, the evidence points to a sensible default: optimize a SAS thoroughly first, and add agents only when a controlled comparison shows they earn their complexity.\footnote{A reader might reasonably ask whether our expectations unconsciously favored SAS when designing systems. Several experimental controls guard against this risk: Section~\ref{sec:experiments} leads with automated optimizers under minimal human intervention, and Section~\ref{sec:mechanisms} applies a mechanical conversion that runs each MAS in one context. Section~\ref{sec:sx} further evaluates published MAS engineered by their original authors, providing broad evidence that does not depend on our own engineering.}

\FloatBarrier
\label{maintext:end}
\clearpage
\bibliographystyle{plainnat}
\small
\setlength{\bibsep}{2.5pt plus 1pt}
\bibliography{references}
\normalsize

\clearpage
\appendix

Appendices~\ref{app:systems} and~\ref{app:statistics} detail our systems, splits, budgets, and statistical methods, Appendices~\ref{app:results_e1}--\ref{app:sx_results} extend Sections~\ref{sec:experiments}--\ref{sec:sx}, and Appendices~\ref{app:cost}--\ref{app:reproducibility} cover cost, latency, and reproducibility.

\section{Systems, optimizers, benchmarks, and budgets}
\label{app:systems}

\subsection{Optimizers, selection, and optimization budgets}
\label{app:development}

\paragraph{Published optimizers and pool selection.} Every optimizer keeps its published search loop without updating model weights or accessing reference answers; we omit MASS \citep{mass_iclr2026} because it has no official implementation. Starting from $S_0$ on training minibatches, prompt-only GEPA \citep{gepa_iclr2026} evolves a Pareto pool of instructions while AutoSaddler \citep{autosaddler2026} proposes prompt and controller diffs from failed traces. Among MAS optimizers, AFlow \citep{aflow_iclr2025} searches Python workflow graphs via Monte Carlo tree search, whereas FlowBank \citep{flowbank2026} builds a workflow bank and either routes tasks with a local encoder \citep{xiao2024cpack} or runs one fixed workflow. In each survey comparison, the SAS pool compares $S_0$ with prompt-only GEPA, AutoSaddler, and SAS-only code-editing GEPA. The MAS pool keeps MAS-optimizer returns that use multiple contexts on at least 90\% of validation runs and excludes the rest rather than moving them to the SAS pool. Within each pool, ties are broken by fewer model calls (Table~\ref{tab:app_candidates}).

\paragraph{Code-editing GEPA.} Extending GEPA to both code and prompts, each iteration inspects a parent's traces on four or six training tasks, rewrites one file, and promotes candidates that beat their parent's minibatch score onto GEPA's validation set. Whereas \textit{MAS-permitted} allows extra contexts within shared run limits, \textit{SAS-only} scores any multi-context run zero. Survey runs start from $S_0$ (or AutoSaddler's SAS on AutomationBench) and use the validation split as GEPA's validation set, whereas seed-agent searches use part of validation as a final gate that decides whether the finalist replaces the seed agent.

\paragraph{MAS-required and SAS-only searches.} From $S_0$, AutoSaddler's \textit{MAS-required} policy keeps candidates that use multiple contexts on at least 90\% of runs without falling back to $S_0$, whereas \textit{SAS-only} rejects multi-context candidates and keeps $S_0$ unless beaten on validation. Under matched 260-evaluation and dollar limits, we run three searches per policy on BBEH and AutomationBench across all four worker models with Sonnet~5 proposing edits. We replicate the Sonnet~4.6 and Gemini~3.8 Flash searches with Sonnet~4.6 proposing (Appendix~\ref{app:policy}), and pair each SAS-only BBEH search with a SAS-only code-editing GEPA search evaluating the same number of candidates (6 to 13).

\paragraph{Optimization budgets and blinding.} To equalize execution feedback between methods that screen many small minibatches and methods that validate fewer finalists, we measure optimization budgets in \textit{task evaluations} (one candidate run on one development task). Survey searches allow 520 evaluations on BBEH and AutomationBench, with most methods run twice per model, whereas BrowseComp-Plus uses a 96-evaluation budget (3 to 9 validated candidates) because the default 520-evaluation schedule would have cost about US\$20,000 across the BrowseComp-Plus searches. Hand-designed systems share matched budgets on development tasks alone without access to test tasks or reference answers, freezing all prompts and controller code before test runs. Likewise, we built the WideSearch notebook agent without reading A-MapReduce's paper or code, and built an independent ADRS SAS on an external problem without ScientistOne's code.

\subsection{Benchmarks, splits, and test sets}
\label{app:splits}

\paragraph{Split rules.} Three rules govern the splits in Table~\ref{tab:app_splits}. Every comparison's test set is disjoint from the development tasks of every system it compares, except on ADRS, where evaluating ScientistOne on the four problems its authors used for development favors the published MAS. Tasks referenced in a published system's prompts or memory are excluded from testing (27 WideSearch tasks for A-MapReduce and one SWE-bench Lite instance for HyperAgent), and subsampled test sets are stratified by family or domain. In Table~\ref{tab:summary}, every AutomationBench survey row uses all 300 test tasks with two runs per task.

\begin{table}[htbp]
\caption{\textbf{Benchmarks and task splits.} Total tasks, development splits, and primary disjoint test sets (runs per system in parentheses).}
\label{tab:app_splits}
\centering\footnotesize
\setlength{\tabcolsep}{5pt}
\resizebox{\linewidth}{!}{%
\begin{tabular}{@{}llll@{}}
\toprule
Benchmark & Total tasks & Development tasks & Primary test sets (runs) \\
\midrule
BBEH & 4,520 (23 families) & 240 (survey); 677--790 (searches) & 498 / 4,231 (1); 343 / 736 (1) \\
AutomationBench & 600 (6 domains) & 180 (survey); 300 (searches) & 300 (2) \\
BrowseComp-Plus & 830 queries & 220 (survey, hand); 320--340 (searches, compute) & 609 (1--2); 509 / 368 (1) \\
SWE-bench Lite & 300 test + 77 dev & 40--48 dev instances & 300 (1--2) \\
WideSearch & 200 (174 clusters) & 60 (32 used) & 140 (1) \\
ADRS \& SkyDiscover & 4 + 5 problems & 1 external problem (SAS) & 4 ADRS (5); 5 SkyDiscover (5) \\
\bottomrule
\end{tabular}%
}
\end{table}

\paragraph{Development and test splits.} Survey runs split development tasks into training and validation ($120 + 120$ on BBEH, $90 + 90$ on AutomationBench v1.0.6, and $100 + 120$ on BrowseComp-Plus) and evaluate on the remaining test tasks. Studies that start from a seed agent draw fresh validation tasks so the seed agent has no head start, leaving 509 and 368 disjoint test queries on BrowseComp-Plus and 343 on BBEH. AutoSaddler's policy searches likewise use larger development splits and evaluate on 300 AutomationBench tasks or 32 tasks per BBEH family (736 total), while SWE-bench Lite augments its 23 official development instances with 54 disjoint SWE-rebench instances. Because two $S_0$ runs agree on 95.8--97.5\% of BBEH tasks and 88.3--93.3\% of BrowseComp-Plus queries, single-run test sets of 343 to 4,231 tasks already yield narrow confidence intervals ($\pm 0.7$ to $\pm 3.5$ points).

\subsection{Budgets, models, and grading}
\label{app:budgets}

\paragraph{Per-task limits.} Compared systems share identical per-task limits that all contexts of a MAS draw from together. Runs allow 16 model calls in 30 minutes on BBEH, 150 model calls in one hour on AutomationBench, and 60 model calls plus 120 tool calls in one hour on 1$\times$ BrowseComp-Plus. SWE-bench Lite allows 90 minutes with 160 model calls and US\$25 in Section~\ref{sec:experiments} versus 100 model calls and US\$8 for 1$\times$ scaling and HyperAgent, while long-horizon limits appear in Appendices~\ref{app:widesearch}--\ref{app:sx_scientistone}.

\paragraph{Context length and compaction.} Context capacity rarely constrains a SAS: Claude Sonnet~4.6 and~5 and Gemini~3.8 Flash never reach their one-million-token windows, and Qwen3-235B stays within its 262,144-token window. Prompts remain below 75,000 tokens on BBEH and 94,000 on AutomationBench, and only uncompacted 1$\times$ Claude Haiku~4.5 hits its smaller window on BrowseComp-Plus (89 of 368 queries; Appendix~\ref{app:bcp_het}). On longer horizons, in-place compaction summarizes earlier tool turns while preserving external notes, triggering near 90,000 tokens on WideSearch (where the Claude and Gemini notebook agents compact in 79 to 93\% of runs and keep median peak prompts at 132,000 to 160,000 tokens) and 140,000 on 2$\times$--4$\times$ BrowseComp-Plus (61--65\% of Claude and 34\% of Gemini~3.8 Flash runs). Prompts regularly exceed 200,000 tokens only in uncompacted 1$\times$ Claude BrowseComp-Plus runs and ScientistOne SAS code logs, where 17.5\% of model calls enter Gemini~3.1 Pro's long-context tier.

\paragraph{Models and grading.} Table~\ref{tab:app_models} lists the inference settings and Vertex AI list prices of all seven models. Whereas AutomationBench, BBEH, and SWE-bench Lite use programmatic graders and WideSearch uses a table grader with an LLM cell judge (Appendix~\ref{app:widesearch}), BrowseComp-Plus retrieves from its corpus via BM25S \citep{lu2024bm25s} and grades final answers against short reference answers with Gemini~3.5 Flash. Blinded manual grading matched Gemini~3.5 Flash on 58 of 60 sampled answers, and independent Sonnet~5 and Gemini~3.8 Flash judges agreed on 107 of 109 (96.7\% and 98.2\%, Cohen's $\kappa = 0.96$).

\begin{table}[htbp]
\caption{\textbf{Models, inference settings, and list prices.} Prices are US\$ per million input, output, and cache-read tokens on Google Cloud Vertex AI.}
\label{tab:app_models}
\centering\footnotesize
\setlength{\tabcolsep}{5pt}
\begin{tabular}{@{}llrrrr@{}}
\toprule
Model (Vertex AI model ID) & Inference settings & Max output & Input & Output & Cache read \\
\midrule
\begin{tabular}[t]{@{}l@{}}Claude Sonnet~5\\[-1pt]{\scriptsize\texttt{claude-sonnet-5}}\end{tabular} & High-effort adaptive thinking & 64,000 & 2.00 & 10.00 & 0.20 \\
\begin{tabular}[t]{@{}l@{}}Claude Sonnet~4.6\\[-1pt]{\scriptsize\texttt{claude-sonnet-4-6}}\end{tabular} & High-effort adaptive thinking & 64,000 & 3.00 & 15.00 & 0.30 \\
\begin{tabular}[t]{@{}l@{}}Claude Haiku~4.5\\[-1pt]{\scriptsize\texttt{claude-haiku-4-5-20251001}}\end{tabular} & Thinking, 16,000-token budget & 64,000 & 1.00 & 5.00 & 0.10 \\
\begin{tabular}[t]{@{}l@{}}Gemini~3.8 Flash\\[-1pt]{\scriptsize\texttt{gemini-3.8-flash}}\end{tabular} & High thinking, temperature 1 & 32,768 & 0.75 & 3.75 & 0.075 \\
\begin{tabular}[t]{@{}l@{}}Gemini~3.1 Pro$^{a}$\\[-1pt]{\scriptsize\texttt{gemini-3.1-pro-preview}}\end{tabular} & Discovery backbone (\S\ref{sec:scientistone}) & -- & 2.00 & 12.00 & 0.20 \\
\begin{tabular}[t]{@{}l@{}}Gemini~3.5 Flash\\[-1pt]{\scriptsize\texttt{gemini-3.5-flash}}\end{tabular} & BrowseComp-Plus judge & -- & 1.50 & 9.00 & 0.15 \\
\begin{tabular}[t]{@{}l@{}}Qwen3-235B\\[-1pt]{\scriptsize\texttt{qwen3-235b-a22b-instruct-2507-maas}}\end{tabular} & Non-thinking, temperature 0.7 & 16,384 & 0.22 & 0.88 & 0.22$^{b}$ \\
\bottomrule
\end{tabular}
\par\smallskip\footnotesize $^{a}$Model calls above 200,000 prompt tokens cost US\$4.00 / 18.00 / 0.40; Claude cache writes cost 1.25$\times$ input. $^{b}$Cached input billed as input.
\end{table}

\subsection{Starting systems}
\label{app:system_definitions}

Each starting agent $S_0$ runs in one context with the same code and prompts for every model; only model-level inference settings differ (Table~\ref{tab:app_models}).

\paragraph{AutomationBench.} $S_0$ keeps the benchmark's system and task messages and adds three sentences on its two tools, endpoint search and endpoint calls:
\begin{quote}\footnotesize
Tool use: call api\_search to discover endpoints, then api\_fetch to read or change state. Check the result of every call before relying on it; if a call fails, read the error and correct the request. When the requested work is complete, reply with a brief summary of what you did and stop.
\end{quote}
Tool results return to the same context; the run ends when the model replies without a tool call or hits a limit, and the benchmark grades the final application state.

\paragraph{BBEH.} $S_0$ answers in at most three turns of one context \citep{madaan2023selfrefine}. It drafts an answer, reviews that draft ending with approval or objection, and revises in a third turn only after an objection:
\begin{quote}\footnotesize
Before this is submitted, review the answer you just gave as if it were someone else's. [\ldots] Look for the specific ways this kind of problem is got wrong: a misread constraint, an off-by-one, a step whose result you never used, [\ldots] Re-derive at least one load-bearing step independently instead of re-reading it.
\end{quote}

\paragraph{BrowseComp-Plus.} $S_0$ researches in one context with two tools, a corpus search and a document reader:
\begin{quote}\footnotesize
1. Break the question into its constraints. Start from the most distinctive one to find candidates.\\
2. For each candidate, verify the remaining constraints against the documents themselves. Do not rely on memory for facts you can check.\\
3. Keep going until one candidate satisfies every constraint, or until the budget is nearly spent.
\end{quote}
Once at most two model calls, no search or open tool calls, or four minutes remain, the next model call runs without tools and asks for the final answer. The starting \textbf{parallel-research MAS} uses the same tools and instructions, with a tool-free coordinator dispatching two or three parallel researchers in separate contexts under dedicated model-call limits before synthesizing their reports.

\paragraph{SWE-bench Lite.} $S_0$ works in one context inside an isolated repository container with bash, file-viewing, and file-editing tools. It inspects the issue description, runs repository tests, edits files, and ends its run by submitting a \texttt{git diff} patch for test-suite evaluation.

\FloatBarrier

\section{Statistical analysis}
\label{app:statistics}

\paragraph{Estimates and intervals.} For each test task, we average each system's runs and take their paired difference, then average across tasks, weighting BBEH's 23 families equally. We compute 95\% paired cluster-bootstrap CIs and two-sided paired sign-flip tests over task clusters: individual tasks (resampled within each BBEH family), repositories on SWE-bench Lite, translation clusters on WideSearch, and problems on ADRS and SkyDiscover.

\paragraph{Multiple comparisons and table coloring.} We apply Holm's correction \citep{holm1979multiple} within each family of contrasts that answers one question in one experiment (for example, one model's survey contrasts or one model's extra-compute contrasts). The families address five questions:
\begin{itemize}
\tightlist
\item optimized MAS against optimized SAS in Section~\ref{sec:experiments} (survey pairs, hand-designed pairs, and controlled searches);
\item MAS against their single-context versions in Section~\ref{sec:mechanisms};
\item extra compute and mixed-capability MAS in Section~\ref{sec:resources};
\item code-editing GEPA against AutoSaddler in Appendix~\ref{app:policy};
\item HyperAgent against our SAS and its single-context version in Section~\ref{sec:hyperagent}.
\end{itemize}
A contrast in these sets is significant when its Holm-adjusted $p < 0.05$ and its CI excludes zero. Result tables color MAS-minus-SAS differences when favoring the \dsas{SAS} or the \dmas{MAS} (Holm-significant above, or CIs excluding zero on WideSearch) and \dneu{gray} otherwise; in Tables~\ref{tab:app_policy} and~\ref{tab:app_bcp_het}, $^{*}$ marks significant SAS-versus-SAS and MAS-versus-MAS contrasts.

\paragraph{Concurrent evaluation and failed runs.} Compared systems run concurrently with interleaved task requests so provider latency shifts affect both arms equally. Transient infrastructure errors are retried up to three times, and any remaining failure or limit-stopped run scores zero under the shared limits.

\FloatBarrier

\section{Optimized SAS and MAS: full results (\texorpdfstring{Section~\ref{sec:experiments}}{Section 3})}
\label{app:results_e1}

\begin{table}[htbp]
\caption{\textbf{Returned systems on validation and test.} Validation / test accuracy (\%, equal task weights). BBEH and BrowseComp-Plus test values come from the original 120-task test sets (two runs each), so they differ from Table~\ref{tab:summary}'s 498-task and 609-query sets; AutomationBench uses all 300 test tasks, as in Table~\ref{tab:summary}; bold marks validation winners, $=$ unchanged starting SAS, and -- unselected returns.}
\label{tab:app_candidates}
\centering\footnotesize
\setlength{\tabcolsep}{3.5pt}
\resizebox{\linewidth}{!}{%
\begin{tabular}{@{}lrrrrrr@{}}
\toprule
 & \multicolumn{2}{c}{AutomationBench} & \multicolumn{2}{c}{BBEH} & \multicolumn{2}{c}{BrowseComp-Plus} \\
\cmidrule(lr){2-3}\cmidrule(lr){4-5}\cmidrule(l){6-7}
 & Sonnet 5 & \begin{tabular}[b]{@{}r@{}}Gemini\\3.8 Flash\end{tabular} & Sonnet 5 & \begin{tabular}[b]{@{}r@{}}Gemini\\3.8 Flash\end{tabular} & Sonnet 5 & \begin{tabular}[b]{@{}r@{}}Gemini\\3.8 Flash\end{tabular} \\
\midrule
\multicolumn{7}{@{}l}{\textit{SAS pool}} \\
$S_0$ & 27.8 / 26.8 & 52.2 / 48.5 & 75.8 / 72.9 & 78.3 / 73.3 & 66.7 / 72.1 & \textbf{83.3} / 79.6 \\
Prompt-only GEPA & 35.6 / -- & 52.2 / -- & 77.5 / 70.8 & 82.5 / 77.1 & \textbf{70.8} / 70.0 & $=$ \\
AutoSaddler & \textbf{37.8} / 37.5 & \textbf{57.8} / 47.2 & \textbf{83.3} / 79.2 & \textbf{85.8} / 81.7 & 65.8 / 71.3 & 83.3 / 81.3 \\
Code-editing GEPA, SAS-only & $=$ & $=$ & 78.3 / 71.7 & 81.7 / 75.8 & 66.7 / 66.3 & $=$ \\
\addlinespace
\multicolumn{7}{@{}l}{\textit{MAS-optimizer returns (\textsuperscript{SAS}: $< 90\%$ multi-context on validation, excluded from MAS pool)}} \\
AFlow & 36.7\textsuperscript{SAS} / -- & 54.4 / -- & 74.2 / 72.1 & 78.3 / 74.2 & 66.7\textsuperscript{SAS} / 61.3 & 86.7\textsuperscript{SAS} / 76.7 \\
FlowBank, fixed & 37.8 / -- & \textbf{54.4} / 56.0 & 77.5 / 70.4 & \textbf{80.0} / 74.6 & \textbf{74.2} / 70.4 & 69.2\textsuperscript{SAS} / 74.2 \\
FlowBank, routed & \textbf{38.9} / 33.2 & 54.4 / -- & 74.2\textsuperscript{SAS} / 72.5 & 80.0 / 74.6 & 74.2 / 70.4 & 73.9\textsuperscript{SAS} / 72.9 \\
Code-editing GEPA, MAS-permitted & $=$\textsuperscript{SAS} & $=$\textsuperscript{SAS} & \textbf{80.8} / 71.3 & 81.5\textsuperscript{SAS} / 77.1 & 68.3\textsuperscript{SAS} / 70.4 & $=$\textsuperscript{SAS} \\
\bottomrule
\end{tabular}%
}
\end{table}

\subsection{Every returned system}
\label{app:all_candidates}

Table~\ref{tab:app_candidates} shows why validation rarely favors a multi-agent design. MAS-capable optimizers frequently collapse to a single context, including every Gemini~3.8 Flash return on BrowseComp-Plus, and the candidates that remain multi-context on BBEH and BrowseComp-Plus still trail AutoSaddler's SAS on test. Even among the selected MAS, BBEH systems often skip inter-agent communication and run independent contexts instead (50 of 240 Sonnet~5 runs and 171 of 240 Gemini~3.8 Flash runs). In the Sonnet~4.6 survey, validation selected AutoSaddler's SAS-only and MAS-required returns on BBEH ($77.5\%$ and $79.2\%$ validation accuracy), code-editing GEPA's two policies on AutomationBench ($33.3\%$ each), and $S_0$ and fixed FlowBank on BrowseComp-Plus ($68.3\%$ and $70.0\%$).

Validation noise also accounts for the two cases where a selected SAS trails $S_0$ on test: AutoSaddler on Gemini~3.8 Flash AutomationBench and prompt-only GEPA on Sonnet~5 BrowseComp-Plus led on validation before regressing out of sample. On AutomationBench, that Gemini~3.8 Flash regression leaves AutoSaddler below $S_0$ ($47.2\%$ versus $48.5\%$) and below fixed FlowBank ($56.0\%$, $+8.8$ $[+5.2, +12.5]$), but separate contexts do not produce that lead: FlowBank's own workflow run in one context, itself a SAS, matches its MAS score ($55.5\%$ versus $56.0\%$; Table~\ref{tab:app_conversion}).

\subsection{Why the selected SAS leads on BBEH}
\label{app:bbeh_ingredients}

AutoSaddler's selected SAS keeps its lead across all 4,231 BBEH tasks on Sonnet~5, Gemini~3.8 Flash, and transferred Sonnet~4.6 runs (Table~\ref{tab:app_bbeh}, top), while tying on Qwen3-235B ($+2.4$ $[-1.2, +6.1]$ over 498 tasks). Nearly the entire SAS lead comes from \textit{hyperbaton} (inferring English adjective order from examples), as excluding hyperbaton shrinks the gap near zero on Claude Sonnet~4.6 and~5 and cuts most of it on Gemini~3.8 Flash.

\begin{table}[htbp]
\caption{\textbf{BBEH extended checks and AutoSaddler edits.} Top: selected MAS minus selected SAS (points) over 4,231 test tasks with and without hyperbaton. Bottom: isolated main effects of AutoSaddler's prompt and extraction edits over 227 disjoint tasks.}
\label{tab:app_bbeh}
\centering\footnotesize
\setlength{\tabcolsep}{4pt}
\begin{tabular}{@{}llll@{}}
\toprule
Comparison / subset & Sonnet 5 & Gemini 3.8 Flash & Sonnet 4.6 \\
\midrule
\multicolumn{4}{@{}l}{\textit{Selected MAS $-$ selected SAS (Sonnet~5 pair transferred to Sonnet~4.6)}} \\
All 23 families (4,231 tasks) & \dsas{$-3.5$ $[-4.3, -2.7]$} & \dsas{$-6.4$ $[-7.2, -5.7]$} & \dsas{$-4.1$ $[-5.0, -3.3]$} \\
Excluding hyperbaton (4,043 tasks) & \dneu{$-0.6$ $[-1.4, +0.2]$} & \dsas{$-2.5$ $[-3.3, -1.8]$} & \dneu{$-0.8$ $[-1.6, +0.1]$} \\
\midrule
\multicolumn{4}{@{}l}{\textit{Isolated prompt and extraction effects in AutoSaddler's SAS}} \\
AutoSaddler prompt $-$ $S_0$ prompt & $+4.8$ $[+1.9, +7.7]$ & $+2.7$ $[+0.03, +5.4]$ & -- \\
AutoSaddler extraction $-$ $S_0$ extraction & $-2.6$ $[-5.1, -0.2]$ & $+4.7$ $[+1.8, +7.4]$ & -- \\
\bottomrule
\end{tabular}
\end{table}

AutoSaddler made two edits to $S_0$: a prompt rule for combining ordering constraints across examples,
\begin{quote}\footnotesize
When you must infer a rule, order, or set of constraints from several separate given
examples and then judge which of several candidate answers satisfy it, watch for evidence
that splits into two or more pieces that no single given example ever joins together. [\ldots]
\end{quote}
and fallback extraction code for unformatted drafts. Crossing both prompts with both extractors on 227 disjoint BBEH tasks isolates each edit (Table~\ref{tab:app_bbeh}, bottom): pooled across models, the prompt gains $+75.0$ points on the 10 hyperbaton tasks versus $+0.5$ elsewhere. By contrast, the extractor hurts Sonnet~5, helps Gemini~3.8 Flash rescue unformatted drafts, and ties a generic final-answer prompt ($+0.4$ points), showing that one domain-relevant prompt rule drives the BBEH lead.

\subsection{Controlled searches: MAS-permitted versus SAS-only}
\label{sec:repaired}

From AutoSaddler's SAS on BBEH (12 searches per model) and the hand-designed BrowseComp-Plus SAS (16 on Sonnet~5, 12 on Gemini~3.8 Flash), code-editing GEPA replaces the seed agent only when a finalist wins on validation (Table~\ref{tab:app_search}). Allowing multi-agent edits rarely yields a winning MAS, nor does pool filtering or validation gating hide stronger candidates. BBEH searches keep 17 of 136 MAS versus 37 of 253 SAS candidates, and rejected finalists average $+0.9$ and $-1.0$ points from the seed agent. Twelve additional Sonnet~5 BBEH searches across prompt-only GEPA, AutoSaddler, AFlow, and FlowBank likewise fail to beat the seed agent.

\begin{table}[htbp]
\caption{\textbf{Controlled searches with code-editing GEPA.} Candidate counts and expected accuracy (\%) pooled across Sonnet~5 and Gemini~3.8 Flash over 343 BBEH and 509 BrowseComp-Plus test tasks, with MAS-permitted minus SAS-only differences (points).}
\label{tab:app_search}
\centering\footnotesize
\setlength{\tabcolsep}{4pt}
\begin{tabular}{@{}lrrrrrrrl@{}}
\toprule
 & & & & \multicolumn{3}{c}{MAS candidates} & MAS & Expected \\
\cmidrule(lr){5-7}
Policy & Searches & Changed & Candidates & Written & Ran & Kept & returned & score (\%) \\
\midrule
\multicolumn{9}{@{}l}{\textit{BBEH}} \\
SAS-only & 24 & 11 & 393 & -- & -- & -- & -- & 80.8 \\
MAS-permitted & 24 & 5 & 389 & 151 & 136 & 17 & 1 & 80.7 \\
Difference & & & & & & & & \dneu{$-0.1$ $[-0.5, +0.3]$} \\
\addlinespace
\multicolumn{9}{@{}l}{\textit{BrowseComp-Plus}} \\
SAS-only & 28 & 2 & 415 & -- & -- & -- & -- & 82.5 \\
MAS-permitted & 28 & 8 & 416 & 23 & 18 & 3 & 1 & 82.8 \\
Difference & & & & & & & & \dneu{$+0.3$ $[-0.02, +0.6]$} \\
\bottomrule
\end{tabular}
\par\smallskip\footnotesize
Changed: searches returning a non-seed candidate; Written / Ran / Kept: MAS candidates proposed, executing $\ge 2$ contexts, and retained in GEPA's pool.
\end{table}

\subsection{Searches required to build MAS}
\label{app:policy}

With Sonnet~5, Gemini~3.8 Flash, or Qwen3-235B as the worker model, MAS-required search never significantly beats SAS-only search on BBEH or AutomationBench (Table~\ref{tab:app_policy}). Within SAS-only BBEH search, AutoSaddler beats code-editing GEPA when Sonnet~5 proposes edits because AutoSaddler revises hyperbaton reasoning while GEPA returns $S_0$ in 6 of these 9 searches, and excluding hyperbaton shrinks those gaps to $0.6$--$0.7$ points.

MAS-required search wins significantly only on BBEH with Sonnet~4.6, under either proposing model, by repairing malformed answers. Whereas 6.0--13.7\% of SAS-only Sonnet~4.6 runs end without a parseable answer, MAS-required adds a formatting subagent that cuts failures to 0--4.3\%, and restricting to tasks without format failures eliminates the gain ($+0.2$ and $-2.6$ points). Format repair needs no second context, however: SAS-only code-editing GEPA finds a format-repairing SAS directly (3.3\% failures, $72.8\%$ accuracy), and converting the sequential MAS-required returns to one context matches or beats the MAS in Table~\ref{tab:app_conversion}.

\begin{table}[htbp]
\caption{\textbf{SAS-only and MAS-required searches.} Mean test accuracy (\%) across three searches per policy (best AutoSaddler policy in bold) and paired differences (points) over 736 BBEH and 300 AutomationBench test tasks.}
\label{tab:app_policy}
\centering\footnotesize
\setlength{\tabcolsep}{4pt}
\begin{tabularx}{\textwidth}{@{}Yllll@{}}
\toprule
Search / contrast & Sonnet 5 & Gemini 3.8 Flash & Sonnet 4.6 & Qwen3-235B \\
\midrule
\multicolumn{5}{@{}l}{\textit{BBEH --- Sonnet 5 proposing edits}} \\
$S_0$ & 73.2 & 72.3 & 65.2 & 51.4 \\
AutoSaddler, SAS-only & 76.2 & 77.5 & 68.6 & 52.2 \\
AutoSaddler, MAS-required & \textbf{76.7} & \textbf{78.5} & \textbf{73.1} & \textbf{54.4} \\
Code-editing GEPA, SAS-only & 73.5 & 74.1 & 67.1 & 50.3 \\
MAS-required $-$ SAS-only & \dneu{$+0.5$ $[-0.7, +1.7]$} & \dneu{$+1.1$ $[0.0, +2.2]$} & \dmas{$+4.5$ $[+3.1, +5.9]$} & \dneu{$+2.2$ $[+0.3, +4.1]$} \\
Code-editing GEPA $-$ AutoSaddler (SAS-only) & $-2.7$ $[-4.0, -1.5]^{*}$ & $-3.4$ $[-4.2, -2.5]^{*}$ & $-1.5$ $[-2.8, -0.3]^{*}$ & $-1.9$ $[-3.9, +0.1]$ \\
\addlinespace
\multicolumn{5}{@{}l}{\textit{BBEH --- Sonnet 4.6 proposing edits}} \\
$S_0$ & -- & 74.3 & 65.1 & -- \\
AutoSaddler, SAS-only & -- & 76.3 & 67.3 & -- \\
AutoSaddler, MAS-required & -- & \textbf{77.4} & \textbf{74.6} & -- \\
Code-editing GEPA, SAS-only & -- & 75.5 & 68.7 & -- \\
MAS-required $-$ SAS-only & -- & \dneu{$+1.1$ $[-0.1, +2.3]$} & \dmas{$+7.3$ $[+5.8, +8.8]$} & -- \\
Code-editing GEPA $-$ AutoSaddler (SAS-only) & -- & $-0.8$ $[-1.6, -0.1]$ & $+1.4$ $[-0.1, +2.9]$ & -- \\
\midrule
\multicolumn{5}{@{}l}{\textit{AutomationBench --- Sonnet 5 proposing edits}} \\
$S_0$ & 26.3 & 45.8 & 21.0 & 0.3 \\
AutoSaddler, SAS-only & \textbf{32.5} & 46.4 & \textbf{27.1} & \textbf{1.3} \\
AutoSaddler, MAS-required & 30.5 & \textbf{47.7} & 25.1 & \textbf{1.3} \\
MAS-required $-$ SAS-only & \dneu{$-2.0$ $[-4.3, +0.4]$} & \dneu{$+1.3$ $[-1.1, +3.5]$} & \dneu{$-2.0$ $[-4.0, -0.1]$} & \dneu{$0.0$ $[-0.6, +0.6]$} \\
\addlinespace
\multicolumn{5}{@{}l}{\textit{AutomationBench --- Sonnet 4.6 proposing edits}} \\
$S_0$ & -- & 47.8 & 21.7 & -- \\
AutoSaddler, SAS-only & -- & 47.5 & \textbf{23.1} & -- \\
AutoSaddler, MAS-required & -- & \textbf{48.5} & 23.0 & -- \\
MAS-required $-$ SAS-only & -- & \dneu{$+1.0$ $[-1.2, +3.2]$} & \dneu{$-0.1$ $[-2.0, +1.9]$} & -- \\
\bottomrule
\end{tabularx}
\end{table}

\subsection{Hand-designed systems on BrowseComp-Plus and SWE-bench Lite}
\label{app:research_development}

We paired hand-designed SAS and MAS on BrowseComp-Plus because the starting parallel-research MAS beat $S_0$ before optimization and no automatic optimizer returned a Gemini~3.8 Flash MAS. Revising prompts and controllers across two candidates per side on the 100 training queries lifted SAS validation accuracy 11.7 and 8.4 points above the best automatic SAS on Sonnet~5 and Gemini~3.8 Flash. That stronger SAS also seeds our controlled-search and extra-compute studies.

\paragraph{BrowseComp-Plus SAS.} Both versions build on $S_0$ in one context and forbid ``unknown'' answers. On Sonnet~5, the prompt adds short keyword queries, named-entity searches, and per-constraint document checks, and each draft ends with a \texttt{Confidence: 0--100\%} line. Whenever confidence is at most 50\% or fewer than half the allowed model calls have been used, the controller resumes research up to three times:
\begin{quote}\footnotesize
You still have a substantial research budget left [\ldots]. Your confidence is low, so do not stop yet. Keep researching: [\ldots] Question your current assumptions: maybe a clue means something different, or the candidate is wrong.
\end{quote}
The Gemini~3.8 Flash version requests parallel tool calls per turn, displays remaining budget after each tool result, and checks its first answer once against opened documents:
\begin{quote}\footnotesize
Before this answer is accepted, check it. List each constraint of the question, and for each one say whether a document you opened supports it for your candidate (give the docid) or whether it is unverified.
\end{quote}

\paragraph{BrowseComp-Plus MAS.} Both versions build on the parallel-research MAS and send three researchers with distinct sub-questions and sample queries. With Sonnet~5, the coordinator either accepts a verified answer or sends one to three researchers on a second pass with a digest of all reports:
\begin{quote}\footnotesize
If a candidate answer is already verified against documents on the question's key constraints and no report contradicts it, reply \{"done": true\}. Otherwise assign round-2 work to 1-3 researchers [\ldots]: verify a specific candidate against the unverified constraints; resolve a disagreement between candidates; follow an open lead; or attack from a clue nobody has tried yet.
\end{quote}
With Gemini~3.8 Flash, if the initial reports do not settle on a supported answer, two new contexts verify the leading candidates against every constraint.

\paragraph{SWE-bench Lite.} On SWE-bench Lite, the hand-designed MAS pairs a localization context (which reproduces the issue and writes a fault specification) with a patching context that edits files and submits a diff after review. Across five iterations and 198 runs on 48 SWE-rebench development instances \citep{badertdinov2025swerebench}, it improved on $S_0$ with Gemini~3.8 Flash by cutting empty-patch exits from 95 of 600 test runs to 22. Optimizing the SAS under a matched budget (five iterations, 211 runs on 40 development instances) added \texttt{git status} and \texttt{git diff} checks, clean \mbox{\texttt{python -B}} test runs, and a final-turn submission gate. Those safeguards reduced empty Gemini~3.8 Flash runs to 8 and reversed the MAS lead (Table~\ref{tab:summary}, bottom), whereas Claude Sonnet~4.6 and~5 already submitted patches reliably in $S_0$.

\paragraph{Claude Code CLI check.} On SWE-bench Lite, production Claude Code CLI v2.1.299 with Sonnet~5 and subagent tools enabled spawned subagents on 0 of 300 test runs and matched a single run of our SAS at higher cost (73.3\% versus 73.7\%, US\$0.43 versus US\$0.33; $-0.3$ $[-3.6, +2.2]$). With the unused subagent tools removed, it scored 70.7\% at US\$0.36, 2.7 points below the version with those tools ($+2.7$ $[-3.3, +7.1]$).

\FloatBarrier

\section{MAS and their single-context versions (\texorpdfstring{Section~\ref{sec:mechanisms}}{Section 4.1})}
\label{app:conversion}

\begin{table}[htbp]
\caption{\textbf{Scores of MAS and their single-context versions.} Accuracy (\%, better in bold) and MAS minus single-context differences (points) across the extended test sets (Table~\ref{tab:app_splits}).}
\label{tab:app_conversion}
\centering\footnotesize
\setlength{\tabcolsep}{4pt}
\begin{tabularx}{\textwidth}{@{}lYlrrl@{}}
\toprule
Benchmark & MAS & Model & MAS & Single context & Difference \\
\midrule
AutomationBench & Selected MAS & Sonnet 5 & 33.2 & \textbf{38.3} & \dsas{$-5.2$ $[-8.7, -1.7]$} \\
 & & Gemini 3.8 Flash & \textbf{56.0} & 55.5 & \dneu{$+0.5$ $[-2.0, +3.0]$} \\
 & & Sonnet 4.6 & 26.0 & \textbf{31.2} & \dsas{$-5.2$ $[-8.7, -1.8]$} \\
 & MAS-required & Sonnet 5 & \textbf{30.4} & 26.1 & \dmas{$+4.3$ $[+1.9, +6.8]$} \\
 & & Gemini 3.8 Flash & \textbf{47.6} & 46.8 & \dneu{$+0.8$ $[-1.1, +2.7]$} \\
 & & Sonnet 4.6 & \textbf{24.8} & 24.0 & \dneu{$+0.8$ $[-1.3, +2.9]$} \\
\addlinespace
BBEH & Selected MAS & Sonnet 5 & 74.6 & \textbf{74.7} & \dneu{$-0.1$ $[-0.9, +0.8]$} \\
 & & Gemini 3.8 Flash & 75.0 & \textbf{76.4} & \dsas{$-1.4$ $[-2.1, -0.7]$} \\
 & & Sonnet 4.6$^{a}$ & \textbf{73.2} & 72.8 & \dneu{$+0.5$ $[-0.4, +1.3]$} \\
 & & Qwen3-235B$^{a}$ & \textbf{53.4} & 51.2 & \dneu{$+2.2$ $[-1.6, +6.1]$} \\
 & MAS-required & Sonnet 5 & \textbf{76.7} & 76.3 & \dneu{$+0.4$ $[-0.7, +1.5]$} \\
 & & Gemini 3.8 Flash & \textbf{78.5} & 78.0 & \dneu{$+0.5$ $[-0.4, +1.5]$} \\
 & & Sonnet 4.6 & 72.4 & \textbf{74.1} & \dsas{$-1.8$ $[-3.0, -0.5]$} \\
 & & Qwen3-235B & \textbf{54.4} & 53.4 & \dneu{$+1.0$ $[-0.6, +2.6]$} \\
\addlinespace
BrowseComp-Plus & Selected MAS & Sonnet 5 & \textbf{68.4} & 65.5 & \dmas{$+2.9$ $[+0.5, +5.3]$} \\
 & & Sonnet 4.6 & \textbf{70.2} & 66.6 & \dmas{$+3.6$ $[+1.5, +5.8]$} \\
 & Parallel-research & Sonnet 5 & \textbf{71.5} & 64.5 & \dmas{$+7.0$ $[+5.0, +9.1]$} \\
 & & Gemini 3.8 Flash & 78.7 & \textbf{79.2} & \dneu{$-0.5$ $[-2.1, +1.2]$} \\
 & & Sonnet 4.6 & \textbf{69.6} & 65.1 & \dmas{$+4.5$ $[+1.9, +7.1]$} \\
\addlinespace
SWE-bench Lite & Hand-designed MAS & Sonnet 5 & 72.7 & \textbf{73.2} & \dneu{$-0.5$ $[-1.8, +2.1]$} \\
 & & Gemini 3.8 Flash & 66.8 & \textbf{69.8} & \dneu{$-3.0$ $[-6.5, -0.2]$} \\
 & & Sonnet 4.6 & 65.3 & \textbf{66.3} & \dneu{$-1.0$ $[-3.3, +1.1]$} \\
 & & Qwen3-235B & \textbf{28.7} & 26.2 & \dneu{$+2.5$ $[-2.1, +9.4]$} \\
 & HyperAgent & Sonnet 4.6 & 60.0 & \textbf{61.7} & \dneu{$-1.7$ $[-4.8, +1.6]$} \\
\bottomrule
\end{tabularx}
\par\smallskip\footnotesize
$^{a}$Transferred Sonnet~5 survey pair (498 tasks on Qwen3-235B).
\end{table}

To convert a MAS mechanically into its single-context version, our controller executes each subagent's turns sequentially inside one continuing context, preserving every role's prompt and tools behind a transition header. Outside BrowseComp-Plus, one context matches or beats the MAS on every benchmark (Table~\ref{tab:conversion}), gaining $5.2$ points on AutomationBench with Claude Sonnet~4.6 and~5, $1.4$ points on BBEH with Gemini~3.8 Flash, and $1.8$ points on MAS-required BBEH with Sonnet~4.6. The MAS-required AutomationBench cell on Sonnet~5 is significant only when tasks alone are resampled (Table~\ref{tab:app_conversion}): it averages the MAS from two optimizer runs, and resampling those runs as well widens its interval to $[-5.5, +14.3]$ (Table~\ref{tab:conversion}). On AutomationBench and on BBEH with Sonnet~4.6, the MAS-required rows average the two of three searches whose MAS our controller could run in one context, so they differ slightly from Table~\ref{tab:app_policy}.

BrowseComp-Plus on Claude Sonnet~4.6 and~5 is the consistent exception (Table~\ref{tab:app_conversion}). Because mechanical conversion merges the parallel-research MAS's three subagents into one model-call pool, enforcing matched per-phase model-call limits narrows the Sonnet~5 gap from $+7.0$ to $+4.6$ points $[-0.8, +10.0]$ while leaving Gemini~3.8 Flash near zero ($-2.1$ $[-8.3, +4.2]$). Running those three researchers sequentially in separate contexts under the same per-phase limits still scores $75.8\%$ on Sonnet~5 ($+5.8$ points $[+0.8, +11.3]$ over one context) and matches one context on Gemini~3.8 Flash ($-0.4$ $[-5.5, +4.6]$). Since the sequential arm has no concurrency, fresh contexts rather than concurrency explain the Sonnet~5 gap: whereas Sonnet~5 curtails later phases as one context grows (9.7, 4.3, and 3.2 model calls in the three phases, versus about 13 per researcher in separate contexts; Section~\ref{sec:mechanisms}), Gemini~3.8 Flash sustains $16.6$, $10.9$, and $7.3$ model calls across the three single-context phases and preserves accuracy.

\FloatBarrier

\section{Extra compute and mixed-capability MAS (\texorpdfstring{Section~\ref{sec:resources}}{Section 4.2})}
\label{app:research_fresh}

\subsection{Extra compute on BrowseComp-Plus}

\paragraph{Budgets and controllers.} Tuned on validation queries, the 1$\times$, 2$\times$, and 4$\times$ tiers allow 60, 122, and 246 model calls and 120, 240, and 480 tool calls within 60, 75, and 90 minutes. Output limits (0.4--1.6M tokens) and dollar limits scale proportionally from 1$\times$ (US\$9.65, US\$14.47, US\$4.81, and US\$2.44 across Sonnet~5, Sonnet~4.6, Gemini~3.8 Flash, and Qwen3-235B). Within these tiers, the continuation agent drafts an answer inside 40\% of its model-call budget, runs up to six audit-and-search rounds, and compacts near 140,000 tokens, whereas four attempts use a two-stage knockout selector. At 1$\times$, dividing 60 model calls across rounds leaves each phase-one researcher only 8 model calls and 16 tool calls, starving verification on the frontier models (Table~\ref{tab:app_compute_hist}).

\paragraph{Extended test sets and Qwen3-235B.} Extending evaluation to 509 test queries reproduces the main extra-compute findings across all three frontier models (Table~\ref{tab:app_compute_checks}, top). On Qwen3-235B, by contrast, SAS prompts average only 54,000--64,000 tokens, yet 3 to 14 of 120 runs fail per SAS arm. Keeping researcher contexts to 33,000--51,000 tokens lets the communicating MAS finish every run and still lead by $+12.0$ to $+13.5$ points on mutually completed queries.

\paragraph{Oracle bounds and selector design.} For independent attempts to beat continuation, they must solve queries that one continuing search misses and a selector must identify which attempt succeeded (Table~\ref{tab:app_compute_checks}, bottom). Oracle selection, which picks a correct attempt whenever one exists \citep{stroebl2026limits}, shows that the first condition fails on Sonnet~5 and Gemini~3.8 Flash, where attempts miss the same hard queries as continuation. On Sonnet~4.6, by contrast, early single-context stopping leaves a $+5.7$ to $+9.5$-point oracle lead. Approaching that bound requires passing retrieved passages to the selector rather than answers alone, raising accuracy on discordant two-attempt pairs from 51.1\% and 72.7\% to 89.4\% and 81.8\% on Sonnet~5 and Gemini~3.8 Flash. On Sonnet~5, the two-attempt oracle comes from an earlier run in which continuation scored $85.6\%$, which is why its $+0.5$-point lead is smaller than the selector's $+1.6$ points in Table~\ref{tab:research_summary}.

\begin{table}[htbp]
\caption{\textbf{Model calls and wall-clock time in the BrowseComp-Plus extra-compute study.} Mean LLM calls and median / 90th-percentile time (s) per query (scores and costs in Table~\ref{tab:research_summary}).}
\label{tab:app_compute_hist}
\centering\footnotesize
\setlength{\tabcolsep}{3.5pt}
\begin{tabular}{@{}lrrrrrrrr@{}}
\toprule
 & \multicolumn{2}{c}{Sonnet 5} & \multicolumn{2}{c}{Gemini 3.8 Flash} & \multicolumn{2}{c}{Sonnet 4.6} & \multicolumn{2}{c}{Qwen3-235B} \\
\cmidrule(lr){2-3}\cmidrule(lr){4-5}\cmidrule(lr){6-7}\cmidrule(l){8-9}
System & \begin{tabular}[b]{@{}r@{}}LLM\\calls\end{tabular} & p50 / p90 (s) & \begin{tabular}[b]{@{}r@{}}LLM\\calls\end{tabular} & p50 / p90 (s) & \begin{tabular}[b]{@{}r@{}}LLM\\calls\end{tabular} & p50 / p90 (s) & \begin{tabular}[b]{@{}r@{}}LLM\\calls\end{tabular} & p50 / p90 (s) \\
\midrule
\multicolumn{9}{@{}l}{\textit{1$\times$ budget}} \\
Base agent & 22.5 & 147 / 966 & 24.0 & 130 / 501 & 24.4 & 415 / 2,331 & 35.6 & 192 / 461 \\
Communicating MAS & 26.7 & 197 / 505 & 33.8 & 110 / 313 & 24.7 & 531 / 1,801 & 48.6 & 242 / 378 \\
\addlinespace
\multicolumn{9}{@{}l}{\textit{2$\times$ budget}} \\
Continuation agent & 44.7 & 416 / 1,361 & 31.1 & 137 / 647 & 32.8 & 746 / 2,978 & 89.1 & 535 / 731 \\
Two attempts with selection & 45.9 & 215 / 1,103 & 49.7 & 186 / 601 & 48.5 & 613 / 2,933 & 73.8 & 412 / 768 \\
Communicating MAS & 62.6 & 360 / 920 & 48.5 & 129 / 496 & 51.0 & 924 / 2,800 & 98.4 & 540 / 696 \\
\addlinespace
\multicolumn{9}{@{}l}{\textit{4$\times$ budget}} \\
Continuation agent & 49.2 & 418 / 1,714 & 34.4 & 130 / 805 & 40.2 & 728 / 4,114 & 127.6 & 715 / 1,097 \\
Four attempts with selection & 91.7 & 364 / 1,247 & 99.9 & 235 / 738 & 98.4 & 941 / 3,280 & 151.0 & 640 / 1,502 \\
Communicating MAS & 79.1 & 437 / 1,170 & 66.8 & 172 / 707 & 69.6 & 1,243 / 4,161 & 174.1 & 965 / 1,330 \\
\bottomrule
\end{tabular}
\end{table}

\begin{table}[htbp]
\caption{\textbf{Extended extra-compute checks and selector ablations on BrowseComp-Plus.} Top: differences from the base or continuation agent (points) over 509 test queries (489 for the two- and four-attempt rows). Bottom: oracle and selector contrasts over 368 test queries.}
\label{tab:app_compute_checks}
\centering\footnotesize
\setlength{\tabcolsep}{4pt}
\begin{tabularx}{\textwidth}{@{}Ylll@{}}
\toprule
Comparison & Sonnet 5 & Gemini 3.8 Flash & Sonnet 4.6 \\
\midrule
\multicolumn{4}{@{}l}{\textit{Extended test set}} \\
Communicating MAS (1$\times$) $-$ base agent (1$\times$) & \dsas{$-12.2$ $[-16.1, -8.5]$} & \dneu{$-2.0$ $[-4.1, +0.2]$} & \dsas{$-8.8$ $[-12.2, -5.5]$} \\
Two attempts $-$ continuation agent (2$\times$) & \dneu{$+1.4$ $[-1.4, +4.3]$} & \dneu{$-3.3$ $[-5.5, -1.0]$} & \dneu{$+2.9$ $[+0.2, +5.5]$} \\
Communicating MAS $-$ continuation agent (2$\times$) & \dneu{$-0.4$ $[-3.1, +2.4]$} & \dneu{$-1.8$ $[-3.9, +0.2]$} & \dneu{$+2.2$ $[-0.6, +4.9]$} \\
Four attempts $-$ continuation agent (4$\times$) & \dneu{$+2.5$ $[-0.2, +5.1]$} & \dneu{$-1.2$ $[-3.3, +1.0]$} & \dmas{$+6.3$ $[+3.3, +9.6]$} \\
Communicating MAS $-$ continuation agent (4$\times$) & \dneu{$+3.0$ $[+0.2, +5.7]$} & \dneu{$+0.2$ $[-1.6, +2.0]$} & \dneu{$+4.3$ $[+1.4, +7.3]$} \\
\midrule
\multicolumn{4}{@{}l}{\textit{Oracle bounds and selector ablations}} \\
Oracle over two attempts $-$ continuation agent (2$\times$) & $+0.5$ $[-2.5, +3.5]$ & $-1.4$ $[-3.5, +0.5]$ & $+5.7$ $[+2.5, +9.0]$ \\
Oracle over four attempts $-$ continuation agent (4$\times$) & -- & $+1.9$ $[0.0, +4.1]$ & $+9.5$ $[+6.3, +13.0]$ \\
Evidence-based $-$ answer-only selector (two attempts) & $+4.9$ $[+2.5, +7.3]$ & $+0.5$ $[-0.8, +2.2]$ & -- \\
\bottomrule
\end{tabularx}
\end{table}

\subsection{Extra compute on SWE-bench Lite}
\label{app:swe_compute}

On SWE-bench Lite, per-instance limits double across the 1$\times$, 2$\times$, and 4$\times$ tiers from 100 model calls and US\$8 to 400 model calls and US\$32 within 90 minutes (Table~\ref{tab:app_swe_compute}). At 2$\times$ and 4$\times$, the continuation agent iterates against failing tests in one context, independent attempts apply a test-aware patch selector, and the communicating MAS coordinates subagents across rounds. Neither multi-context design beats continuation on Claude Sonnet~4.6 or~5, and single-context scaling saturates within $+1.0$ point from 1$\times$ to 4$\times$ on Sonnet~5. Although an oracle over two or four attempts reaches $75.3\%$ and $79.3\%$ on Sonnet~5 ($69.7\%$ at 2$\times$ on Sonnet~4.6), test-aware selection cannot distinguish patches that pass the visible tests yet differ on private grading tests.

\begin{table}[htbp]
\caption{\textbf{Extra compute on SWE-bench Lite.} Resolve rate (\%, best per tier in bold), paired difference from the base or continuation agent (points), mean cost, LLM calls, and median / 90th-percentile time.}
\label{tab:app_swe_compute}
\centering\footnotesize
\setlength{\tabcolsep}{4pt}
\begin{tabularx}{\textwidth}{@{}Yrlrrr@{}}
\toprule
System & Resolved (\%) & Difference & Cost (US\$) & LLM calls & p50 / p90 (s) \\
\midrule
\multicolumn{6}{@{}l}{\textit{Sonnet 5 (1$\times$, 2$\times$, and 4$\times$ budgets)}} \\
Base agent (1$\times$) & \textbf{72.7} & -- & \textbf{0.32} & 32.8 & 157 / 454 \\
Communicating MAS (1$\times$) & 70.7 & \dneu{$-2.0$ $[-5.8, +0.7]$} & 0.88 & 73.7 & 333 / 958 \\
\addlinespace
Continuation agent (2$\times$) & \textbf{73.0} & -- & 1.54 & 94.9 & 712 / 1,702 \\
Two attempts with selection (2$\times$) & 71.0 & \dneu{$-2.0$ $[-3.6, +1.9]$} & \textbf{0.77} & 78.6 & 264 / 845 \\
Communicating MAS (2$\times$) & 70.3 & \dneu{$-2.7$ $[-5.5, +1.0]$} & 0.97 & 85.3 & 394 / 1,047 \\
\addlinespace
Continuation agent (4$\times$) & \textbf{73.7} & -- & 1.67 & 97.5 & 739 / 1,877 \\
Four attempts with selection (4$\times$) & 72.3 & \dneu{$-1.3$ $[-3.5, +4.1]$} & 1.65 & 169.1 & 385 / 1,190 \\
Communicating MAS (4$\times$) & 73.0 & \dneu{$-0.7$ $[-2.5, +4.4]$} & \textbf{1.07} & 95.8 & 440 / 1,316 \\
\midrule
\multicolumn{6}{@{}l}{\textit{Sonnet 4.6 (1$\times$ and 2$\times$ budgets)}} \\
Base agent (1$\times$) & 64.7 & -- & \textbf{0.89} & 44.8 & 295 / 1,004 \\
Communicating MAS (1$\times$) & \textbf{65.3} & \dneu{$+0.7$ $[-1.1, +3.9]$} & 1.72 & 89.5 & 543 / 1,340 \\
\addlinespace
Continuation agent (2$\times$) & 66.3 & -- & 2.69 & 96.4 & 995 / 2,147 \\
Two attempts with selection (2$\times$) & \textbf{67.0} & \dneu{$+0.7$ $[-1.3, +3.2]$} & \textbf{2.02} & 108.0 & 527 / 1,495 \\
Communicating MAS (2$\times$) & 66.0 & \dneu{$-0.3$ $[-3.3, +2.2]$} & 2.45 & 126.9 & 762 / 1,887 \\
\bottomrule
\end{tabularx}
\end{table}

\subsection{Mixed-capability MAS on BrowseComp-Plus}
\label{app:bcp_het}

Pairing a Sonnet~5 coordinator with parallel Haiku~4.5 researchers on BrowseComp-Plus tests whether strong coordination offsets weaker search workers (Table~\ref{tab:app_bcp_het}). At 1$\times$, uncompacted Haiku~4.5 exhausts its context window on 89 queries, and on the remaining 279 queries the mixed MAS matches Haiku~4.5 alone ($-3.2$ $[-9.0, +2.5]$). At 2$\times$, compaction eliminates context exhaustion, yet Haiku~4.5 continuation stays flat at $46.5\%$ by repeating narrow searches. Decomposing the query across rounds with a Sonnet~5 coordinator adds $+20.4$ points, though this 2$\times$ mixed MAS still costs more and scores $12.8$ points below the 1$\times$ Sonnet~5 base agent.

\begin{table}[htbp]
\caption{\textbf{Mixed-capability MAS on BrowseComp-Plus.} Accuracy (\%, best in bold), mean cost (US\$, lowest in bold), LLM calls, and median / 90th-percentile time, with paired differences and cost ratios below.}
\label{tab:app_bcp_het}
\centering\footnotesize
\setlength{\tabcolsep}{3.5pt}
\begin{tabular}{@{}lrrrrrrrr@{}}
\toprule
 & \multicolumn{4}{c}{1$\times$ budget} & \multicolumn{4}{c}{2$\times$ budget} \\
\cmidrule(lr){2-5}\cmidrule(l){6-9}
System / comparison & Acc.\ (\%) & US\$ & \begin{tabular}[b]{@{}r@{}}LLM\\calls\end{tabular} & p50 / p90 (s) & Acc.\ (\%) & US\$ & \begin{tabular}[b]{@{}r@{}}LLM\\calls\end{tabular} & p50 / p90 (s) \\
\midrule
Mixed MAS (Sonnet~5 + Haiku~4.5) & 50.0 & \textbf{0.49} & 28.3 & 245 / 557 & 66.8 & 1.51 & 78.9 & 512 / 1,037 \\
Sonnet~5 SAS (base / continuation) & \textbf{79.6} & 1.25 & 22.1 & 182 / 1,135 & 82.1 & 2.69 & 44.9 & 517 / 1,771 \\
Sonnet~5 MAS & 64.4 & 0.92 & 26.2 & 224 / 533 & \textbf{82.3} & 3.08 & 63.4 & 449 / 1,013 \\
Haiku~4.5 SAS (base / continuation) & 46.5 & 0.59 & 27.2 & 265 / 715 & 46.5 & \textbf{1.25} & 67.6 & 899 / 1,555 \\
Haiku~4.5 MAS & 48.6 & 0.74 & 48.0 & 317 / 509 & 52.7 & 1.54 & 85.5 & 538 / 972 \\
\midrule
\multicolumn{9}{@{}l}{\textit{Paired differences (mixed MAS $-$ comparator, points and cost ratio)}} \\
Mixed MAS $-$ Sonnet~5 SAS & \multicolumn{4}{c}{\dsas{$-29.6$ $[-34.5, -24.7]$} (0.39$\times$ cost)} & \multicolumn{4}{c}{\dsas{$-15.2$ $[-19.6, -10.9]$} (0.56$\times$ cost)} \\
Mixed MAS $-$ Sonnet~5 MAS & \multicolumn{4}{c}{$-14.4$ $[-19.6, -9.0]^{*}$ (0.53$\times$ cost)} & \multicolumn{4}{c}{$-15.5$ $[-20.1, -11.1]^{*}$ (0.49$\times$ cost)} \\
Mixed MAS $-$ Haiku~4.5 SAS & \multicolumn{4}{c}{\dneu{$+3.5$ $[-1.4, +8.4]$} (0.84$\times$ cost)} & \multicolumn{4}{c}{\dmas{$+20.4$ $[+15.5, +25.3]$} (1.21$\times$ cost)} \\
\bottomrule
\end{tabular}
\end{table}

\FloatBarrier

\section{Published MAS comparisons (\texorpdfstring{Section~\ref{sec:sx}}{Section 5})}
\label{app:sx_results}

\subsection{HyperAgent on SWE-bench Lite (\texorpdfstring{Section~\ref{sec:hyperagent}}{Section 5.1})}
\label{app:hyperagent}

Under shared 100-model-call, 90-minute, and US\$8 limits on Sonnet~4.6, we evaluate ported HyperAgent \citep{phan2025hyperagent}, its single-context version, and our optimized SAS across 299 SWE-bench Lite instances, excluding one instance referenced in HyperAgent's prompts (Table~\ref{tab:app_hyperagent}). HyperAgent invokes its Editor subagent on 90.0\% of runs (538 of 598), yet isolated Navigator and Editor contexts re-read files that one context retains, raising cost and 90th-percentile latency (1,615~s versus 925~s) without improving accuracy.

\begin{table}[htbp]
\caption{\textbf{HyperAgent on SWE-bench Lite with Sonnet~4.6.} Resolve rate (\%, best in bold), ported HyperAgent minus each system (points), mean cost, LLM calls, and median / 90th-percentile time.}
\label{tab:app_hyperagent}
\centering\footnotesize
\setlength{\tabcolsep}{4.5pt}
\begin{tabularx}{\textwidth}{@{}Yrlrrr@{}}
\toprule
System & Resolved (\%) & HyperAgent $-$ system & Cost (US\$) & LLM calls & p50 / p90 (s) \\
\midrule
Optimized SAS & \textbf{66.2} & \dneu{$-6.2$ $[-8.1, -1.6]$} & \textbf{0.87} & 43.9 & 324 / 1,021 \\
Ported HyperAgent (MAS) & 60.0 & -- & 1.29 & 40.4 & 331 / 1,615 \\
HyperAgent in one context & 61.7 & \dneu{$-1.7$ $[-4.8, +1.6]$} & 1.06 & \textbf{24.5} & \textbf{218 / 925} \\
\bottomrule
\end{tabularx}
\end{table}

\subsection{WideSearch (\texorpdfstring{Section~\ref{sec:widesearch}}{Section 5.2})}
\label{app:widesearch}

\paragraph{Split and optimization.} WideSearch \citep{widesearch2025} comprises 200 English and Chinese table-building tasks in 174 translation clusters. Placing all 27 tasks referenced in A-MapReduce's prompts and lesson memory into the 60 development tasks leaves 140 primary test tasks (123 clusters), or 163 test tasks (143 clusters) when adding the 23 unused development tasks. Ported A-MapReduce rebuilds its lesson memory from 15 development runs, after which we optimized both the notebook agent (five Sonnet~5 iterations, 138 runs) and A-MapReduce (five iterations per model under a $+2.0$-point validation gate) on 32 development tasks. Adding retry rules, step and batch limits, and shared column definitions raised A-MapReduce's Gemini~3.8 Flash validation Row F1 from 48.0\% to 67.0\%.

\paragraph{Limits, failures, and robustness checks.} All arms share a caching web client, a three-hour limit, and per-task price caps of US\$40 on Sonnet~5 and Gemini~3.8 Flash, US\$60 on Sonnet~4.6, and US\$10 on Qwen3-235B. Ported A-MapReduce leaves 12 to 65 test runs unfinished when malformed batch replies cascade across map workers, whereas those retry and batch rules cut unfinished runs in optimized A-MapReduce to 2 to 22 (Table~\ref{tab:app_widesearch}, top). Although the notebook agent outputs its partial table at a limit while A-MapReduce outputs nothing, excluding tasks on which either system hit its price cap still leaves the notebook agent ahead on every model (Table~\ref{tab:app_widesearch}, bottom). WideSearch cells are judged by Qwen3-235B (mean of two passes) on every model. The notebook agent's lead over optimized A-MapReduce also holds when DeepSeek-V3.2 re-scores the Gemini and Qwen runs and across the 163-task extended set, where merging three independent notebook runs (\textit{three attempts with synthesis}) triples cost without raising Row F1. On Sonnet~4.6, \textit{procedure in one context} was compared with an earlier run of ported A-MapReduce ($26.6\%$ Row F1) and of A-MapReduce optimized on Gemini~3.8 Flash ($36.4\%$), so its two differences in Table~\ref{tab:widesearch} use those scores. The one-context row in Table~\ref{tab:widesearch} runs A-MapReduce's original procedure, not its optimized version. It also reads web pages differently: A-MapReduce has the model summarize each page, whereas the one-context agent receives the page excerpts that match its query. On Gemini~3.8 Flash, ported A-MapReduce scores $10.8$ points below this one-context procedure, and optimization then adds $17.7$ points, which puts optimized A-MapReduce $7.0$ points above it.

\begin{table}[htbp]
\caption{\textbf{WideSearch run outcomes, grader checks, and extended test set.} Top: failed or limit-stopped runs out of 140 test tasks (fewest in bold). Bottom: Row F1 differences (points) across subsets, graders, and 163 test tasks.}
\label{tab:app_widesearch}
\centering\footnotesize
\setlength{\tabcolsep}{4pt}
\begin{tabularx}{\textwidth}{@{}Yllll@{}}
\toprule
System / comparison & Sonnet 5 & \begin{tabular}[b]{@{}l@{}}Gemini\\3.8 Flash\end{tabular} & Sonnet 4.6 & Qwen3-235B \\
\midrule
\multicolumn{5}{@{}l}{\textit{Failed or limit-stopped runs (of 140 test tasks)}} \\
Notebook agent (SAS) & \textbf{0} & \textbf{0} & \textbf{2} & \textbf{7} \\
Optimized A-MapReduce & 7 & 2 & 22 & 11 \\
Ported A-MapReduce & 15 & 54 & 65 & 12 \\
Procedure in one context & 8 & 14 & 41 & 17 \\
\midrule
\multicolumn{5}{@{}l}{\textit{Additional Row F1 differences (points)}} \\
Opt.\ A-MapReduce $-$ notebook (price-capped tasks excluded) & \dsas{$-4.1$ $[-7.7, -0.7]$} & \dneu{$-3.3$ $[-7.1, +0.4]$} & \dsas{$-4.3$ $[-8.3, -0.7]$} & \dsas{$-6.9$ $[-10.2, -3.8]$} \\
Opt.\ A-MapReduce $-$ notebook (DeepSeek grader) & -- & \dsas{$-4.2$ $[-8.1, -0.3]$} & -- & \dsas{$-6.8$ $[-10.2, -3.6]$} \\
Opt.\ A-MapReduce $-$ notebook (163 tasks) & \dsas{$-5.0$ $[-8.6, -1.4]$} & \dsas{$-4.1$ $[-7.6, -0.6]$} & \dsas{$-6.2$ $[-10.0, -2.6]$} & -- \\
Three attempts with synthesis $-$ notebook (163 tasks) & \dneu{$-0.8$ $[-3.7, +2.1]$} & \dneu{$-0.6$ $[-4.0, +2.6]$} & -- & -- \\
\bottomrule
\end{tabularx}
\end{table}

\subsection{ScientistOne's discovery system (\texorpdfstring{Section~\ref{sec:scientistone}}{Section 5.3})}
\label{app:sx_scientistone}

\paragraph{Systems and cost-parity scoring.} All arms run five times per problem on Gemini~3.1 Pro under 100 evaluator calls, eight hours, and US\$100, scoring percentage gain over the initial program on ADRS and 100 times the gain in SkyDiscover's combined score over the initial program (failed runs score zero). With only four or five problems per benchmark, the intervals in Table~\ref{tab:app_scientistone} describe the spread across problems rather than test significance. Because longer SAS contexts cross Gemini~3.1 Pro's long-context pricing tier, Table~\ref{tab:app_scientistone} evaluates SAS runs capped at ScientistOne's per-problem spend (US\$44.72 versus US\$44.82 per run on ADRS and US\$43.11 versus US\$43.59 on SkyDiscover). Table~\ref{tab:scientistone} reports uncapped SAS runs, and its published ScientistOne scores are the best of three seeds. We refined our primary SAS on \texttt{cant-be-late} and built an \textit{independent SAS} from scratch without ScientistOne's code on \texttt{PRISM}, keeping both development problems outside the test sets. Finally, a two-arm ADRS ablation asks whether branching matters within ScientistOne's own multi-agent scaffold. Keeping its ideator, solver, auditor, and checkpointer roles, we compare ScientistOne's five \textit{parallel branches} against \textit{one solver context} that receives all 100 evaluator calls. Because in two development runs ScientistOne's solver ended a single context after only 10 and 15 of its 100 evaluator calls, both ablation arms run the solver with a loop that continues until the evaluator budget is spent.

\paragraph{Results on ADRS and SkyDiscover.} At per-problem cost parity, our primary SAS beats ScientistOne across all four ADRS problems ($28.7$ versus $22.8$ points; Table~\ref{tab:app_scientistone}, top), where capping spend also avoids late timed-out edits on Transaction scheduling ($51.9$ versus $39.6$ uncapped in Table~\ref{tab:scientistone}). The independent SAS likewise leads at cost parity ($27.5$ versus $25.0$ points), winning two problems, tying on EPLB, and trailing within noise on LLM-SQL ($+0.7$ $[-1.7, +3.1]$). Within ScientistOne's multi-role scaffold, five parallel branches beat one solver context ($26.9$ versus $22.0$ points), yet a single compacting SAS without helper roles beats both. On SkyDiscover, the SAS leads on all five test problems at cost parity ($78.4$ versus $60.8$ points; Table~\ref{tab:app_scientistone}, bottom), as multi-role handoffs leave 8 of 25 ScientistOne runs without a valid program compared with 1 of 25 SAS runs. Without the cap, the SAS averages $74.6$ points, and ScientistOne leads on Heilbronn triangles ($93.8$ versus $79.0$).

\paragraph{Published reference scores in SkyDiscover.} Table~\ref{tab:app_skydiscover} places our five-run Gemini~3.1 Pro scores alongside external single-run reference scores from \citet{skydiscover2026}. On all four mathematical problems, our SAS matches or surpasses the human SOTA reference scores and SkyDiscover's GPT-5 evolutionary baselines. Rescoring the overlapping ADRS problems in SkyDiscover's evaluator shows the same pattern: Cloudcast reaches $582.38$ best ($586.56$ mean) versus $626.24$ human SOTA, and EPLB reaches $0.1453$ ($0.1450$ mean) versus $0.1265$. On signal processing, by contrast, population-based evolutionary search (\textit{Ada/EvoX} and GEPA) reaches higher scores even on Gemini~3.0 Pro and GPT-5, as broad search across distinct filter families matters more than single-trajectory refinement.

\begin{table}[htbp]
\caption{\textbf{ScientistOne's discovery system at per-problem cost parity.} Mean program improvement over the initial program (points, five runs per problem; bold marks the better arm in each pair) and paired differences (MAS minus SAS, or 5 branches minus 1 solver) on ADRS (top) and SkyDiscover (bottom).}
\label{tab:app_scientistone}
\centering\footnotesize
\setlength{\tabcolsep}{4pt}
\begin{tabularx}{\textwidth}{@{}Yrrrrrr@{}}
\toprule
 & \multicolumn{2}{c}{Primary (cost parity)} & \multicolumn{2}{c}{Independent SAS (cost parity)} & \multicolumn{2}{c}{Branching ablation} \\
\cmidrule(lr){2-3}\cmidrule(lr){4-5}\cmidrule(l){6-7}
ADRS problem & ScientistOne & SAS & ScientistOne & SAS & 5 branches & 1 solver \\
\midrule
Cloudcast & 40.0 & \textbf{40.3} & 40.1 & \textbf{40.3} & \textbf{40.3} & 36.8 \\
EPLB & 9.2 & \textbf{14.8} & 11.8 & 11.8 & \textbf{12.0} & 3.5 \\
LLM-SQL & 6.2 & \textbf{7.7} & \textbf{7.6} & 6.8 & \textbf{6.6} & 5.0 \\
Transaction scheduling & 35.9 & \textbf{51.9} & 40.6 & \textbf{51.0} & \textbf{48.8} & 42.5 \\
\midrule
Four-problem mean & 22.8 & \textbf{28.7} & 25.0 & \textbf{27.5} & \textbf{26.9} & 22.0 \\
Difference (points) & \multicolumn{2}{c}{$-5.9$ $[-12.4, -0.9]$} & \multicolumn{2}{c}{$-2.5$ $[-7.8, +0.5]$} & \multicolumn{2}{c}{$+5.0$ $[+2.5, +7.4]$} \\
\bottomrule
\end{tabularx}
\par\medskip
\setlength{\tabcolsep}{3.5pt}
\begin{tabularx}{\textwidth}{@{}Yrrrrrr@{}}
\toprule
SkyDiscover problem & Circle pack. & Heilbronn conv. & Heilbronn tri. & Max/min dist. & Signal proc. & Mean \\
\midrule
ScientistOne & 99.9 & 51.8 & 93.8 & 58.6 & $-0.3$ & 60.8 \\
SAS (cost parity) & \textbf{100.0} & \textbf{92.1} & \textbf{98.3} & \textbf{98.0} & \textbf{3.8} & \textbf{78.4} \\
\midrule
MAS $-$ SAS (points) & $0.0$ & $-40.3$ & $-4.5$ & $-39.4$ & $-4.1$ & $-17.7$ $[-32.9, -2.5]$ \\
\bottomrule
\end{tabularx}
\end{table}

\begin{table}[htbp]
\caption{\textbf{Published SkyDiscover reference scores alongside our Gemini~3.1 Pro runs.} Single-run raw objective metrics at 100 evaluator calls from \citet{skydiscover2026} alongside five-run best (mean) scores for ScientistOne and our SAS at cost parity (bold compares Gemini~3.1 Pro arms).}
\label{tab:app_skydiscover}
\centering\footnotesize
\setlength{\tabcolsep}{2.5pt}
\resizebox{\linewidth}{!}{%
\begin{tabular}{@{}lrrrrrrrr@{}}
\toprule
 & \multicolumn{2}{c}{Reference} & \multicolumn{4}{c}{Gemini~3.0 Pro (1 run) \citep{skydiscover2026}} & \multicolumn{2}{c}{Gemini~3.1 Pro: best (mean)} \\
\cmidrule(lr){2-3}\cmidrule(lr){4-7}\cmidrule(l){8-9}
Problem & Human & AlphaEvolve & OpenEvolve & GEPA & ShinkaEvolve & Ada/EvoX & ScientistOne & SAS \\
\midrule
Circle packing rect.\ ($\uparrow$) & 2.3640 & 2.3658 & 2.3658 & 2.2507 & 2.3658 & 2.3658 & \textbf{2.3658} (2.3636) & \textbf{2.3658} (\textbf{2.3646}) \\
Heilbronn convex ($\uparrow$) & 0.0306 & 0.0309 & 0.0280 & 0.0274 & 0.0287 & 0.0296 & 0.0274 (0.0163) & \textbf{0.0306} (\textbf{0.0288}) \\
Heilbronn triangle ($\uparrow$) & 0.0360 & 0.0365 & 0.0350 & 0.0329 & 0.0356 & 0.0365 & \textbf{0.0365} (0.0343) & \textbf{0.0365} (\textbf{0.0359}) \\
Min max/min dist ($\downarrow$) & 12.89 & 12.89 & 12.89 & 12.89 & 12.89 & 12.89 & \textbf{12.89} (12.93$^{a}$) & \textbf{12.89} (\textbf{12.89}) \\
Signal processing ($\uparrow$) & -- & -- & 0.5649 & 0.6798 & 0.5049 & 0.7429 & 0.4841 (0.4841$^{a}$) & \textbf{0.5799} (\textbf{0.5459}$^{a}$) \\
\bottomrule
\end{tabular}%
}
\par\smallskip\footnotesize
\textit{Ada/EvoX}: best of AdaEvolve and EvoX \citep{skydiscover2026}. $^{a}$Valid-run mean.
\end{table}

\FloatBarrier

\section{Cost and time}
\label{app:cost}

\begin{table}[htbp]
\caption{\textbf{Cost and time per task.} Mean cost (US\$) and median and 90th-percentile wall-clock time (s, lower in bold within each pair) of each compared SAS and MAS across Table~\ref{tab:summary}, HyperAgent, and WideSearch.}
\label{tab:app_cost}
\centering\footnotesize
\setlength{\tabcolsep}{3.5pt}
\begin{tabular}{@{}llrrrrrr@{}}
\toprule
 & & \multicolumn{2}{c}{Cost (US\$)} & \multicolumn{2}{c}{Median (s)} & \multicolumn{2}{c}{90th percentile (s)} \\
\cmidrule(lr){3-4}\cmidrule(lr){5-6}\cmidrule(l){7-8}
Comparison & Model & SAS & MAS & SAS & MAS & SAS & MAS \\
\midrule
AutomationBench, selected & Sonnet~5 & \textbf{0.26} & 0.35 & \textbf{124} & 167 & \textbf{642} & 663 \\
 & Gemini~3.8 Flash & 0.42 & 0.42 & \textbf{637} & 764 & \textbf{1,563} & 1,730 \\
 & Sonnet~4.6 & \textbf{0.47} & 1.06 & \textbf{170} & 498 & \textbf{337} & 814 \\
\addlinespace
BBEH, selected & Sonnet~5 & \textbf{0.25} & 0.38 & \textbf{111} & 171 & \textbf{535} & 886 \\
 & Gemini~3.8 Flash & \textbf{0.14} & 0.34 & \textbf{190} & 503 & \textbf{411} & 947 \\
 & Sonnet~4.6 & \textbf{0.48} & 0.79 & 187 & \textbf{170} & \textbf{962} & 1,206 \\
\addlinespace
BrowseComp-Plus, selected & Sonnet~5 & \textbf{0.86} & 1.38 & \textbf{156} & 268 & \textbf{607} & 1,236 \\
 & Sonnet~4.6 & \textbf{4.14} & 4.63 & \textbf{547} & 942 & \textbf{2,299} & 3,361 \\
BrowseComp-Plus, hand-designed & Sonnet~5 & 1.24 & \textbf{1.16} & \textbf{240} & 326 & 1,252 & \textbf{819} \\
 & Gemini~3.8 Flash & \textbf{0.61} & 1.85 & \textbf{397} & 444 & 2,121 & \textbf{1,618} \\
 & Sonnet~4.6 & \textbf{2.31} & 2.60 & \textbf{404} & 448 & 2,362 & \textbf{1,680} \\
\addlinespace
SWE-bench Lite, hand-designed & Sonnet~5 & \textbf{0.34} & 0.99 & \textbf{252} & 691 & \textbf{692} & 1,323 \\
 & Gemini~3.8 Flash & \textbf{1.14} & 1.47 & \textbf{906} & 1,171 & \textbf{1,995} & 2,773 \\
 & Sonnet~4.6 & \textbf{0.90} & 1.30 & \textbf{318} & 487 & \textbf{993} & 1,184 \\
 & Qwen3-235B & 0.15 & 0.15 & \textbf{1,015} & 1,547 & \textbf{2,751} & 3,656 \\
SWE-bench Lite, HyperAgent & Sonnet~4.6 & \textbf{0.87} & 1.29 & \textbf{324} & 331 & \textbf{1,021} & 1,615 \\
\addlinespace
WideSearch, optimized A-MapReduce & Sonnet~5 & \textbf{3.14} & 8.94 & \textbf{725} & 900 & \textbf{1,963} & 2,997 \\
 & Gemini~3.8 Flash & \textbf{2.64} & 8.53 & \textbf{677} & 1,941 & \textbf{1,552} & 4,186 \\
 & Sonnet~4.6 & \textbf{6.64} & 21.48 & \textbf{1,868} & 3,248 & \textbf{6,257} & 8,272 \\
 & Qwen3-235B & 1.07 & \textbf{0.71} & 5,722 & \textbf{621} & 11,864 & \textbf{1,768} \\
\bottomrule
\end{tabular}
\end{table}

\paragraph{Why a SAS is usually cheaper.} Although a SAS re-reads its growing context on every turn, cached input tokens cost only a tenth of uncached input on Claude and Gemini (Table~\ref{tab:app_models}), and 83--96\% of a Claude SAS's input comes from cache. By contrast, a MAS writes each subagent context fresh and generates extra output in handoff reports, producing 1.7$\times$ the output and costing 1.2$\times$ as much at equal total tokens on 2$\times$ Gemini~3.8 Flash BrowseComp-Plus. One context also costs more when prompts cross a long-context pricing tier or cache less input, as on Gemini~3.8 Flash (47--77\% cached), where converting the parallel-research MAS to one context raises cost 1.2$\times$. The SWE-bench Lite continuation agent likewise costs 1.1 to 1.6 times as much as the communicating MAS at 2$\times$ and 4$\times$ (Table~\ref{tab:app_swe_compute}). In the extra-compute comparison of Section~\ref{sec:resources}, the 1.2 to 1.6 times cost holds on the Claude and Gemini models and the 0.68 to 0.88 times 90th-percentile latency on Sonnet~5 and Gemini~3.8 Flash (Tables~\ref{tab:research_summary} and~\ref{tab:app_compute_hist}); on Qwen3-235B, the MAS costs 0.89 to 1.22 times as much and takes 0.95 to 1.21 times as long at the 90th percentile, and on Sonnet~4.6 its 90th-percentile latency is 0.94 to 1.01 times that of continuation.

\paragraph{When a MAS is faster.} Whether a MAS reduces wall-clock time depends on whether its subagents run concurrently without multiplying total work (Table~\ref{tab:app_cost}). Because the survey's selected MAS invoke subagents sequentially, they run slower at the median than the selected SAS in all but one comparison. Even parallel map workers on WideSearch take longer on the frontier models because manager decomposition and row merging multiply total model calls roughly fivefold (Section~\ref{sec:widesearch}), helping only under Qwen3-235B endpoint queueing. Latency drops only when subtasks run in parallel without heavy coordination: executing the parallel-research MAS concurrently rather than serially cuts median time by 34--53\%, and the hand-designed BrowseComp-Plus MAS lowers 90th-percentile latency to 0.65--0.76$\times$ the SAS.

\FloatBarrier

\section{Compute and reproducibility}
\label{app:reproducibility}

All models ran on Google Cloud Vertex AI, with costs computed from provider-reported token counts at list prices (Table~\ref{tab:app_models}). Benchmark hosts and containerized evaluators (AutomationBench and SWE-bench Lite) ran on a 32-vCPU, 125-GB machine, whereas ADRS and SkyDiscover runs executed on a 208-vCPU machine that pinned each candidate program to an isolated offline core. All benchmarks and evaluators we use are public.%
\end{document}